%% file: main.tex
\PassOptionsToPackage{table}{xcolor}
\documentclass[10pt,twocolumn,letterpaper]{article}
\usepackage[pagenumbers]{cvpr}
\input{preamble}

\definecolor{cvprblue}{rgb}{0.21,0.49,0.74}
\usepackage[pagebackref,breaklinks,colorlinks,allcolors=cvprblue]{hyperref}

\title{
HistoDelta: Forecasting Serial Histology by Learning Only What Changes
}

\author{
Yu-Fan Lin$^{1}$\quad
Chia-Yen Lee$^{2}$\quad
Yixiang Wang$^{3}$\quad
Chih-Chung Hsu$^{2}$\\
Yi-Chen Yeh$^{4}$\quad
Lalit K. Mestha$^{5}$\quad
Xin Li$^{1}$\quad
Ming-Ching Chang$^{1}$\\
$^{1}$University at Albany, SUNY\qquad
$^{2}$National Yang Ming Chiao Tung University\\
$^{3}$University of Bristol\qquad
$^{4}$Taipei Veterans General Hospital\qquad
$^{5}$PathScience Inc.
}

\begin{document}
\addtocontents{toc}{\protect\setcounter{tocdepth}{-1}}
\input{fig/teaser}
\input{sec/0_abstract}
\input{sec/1_intro}
\input{sec/2_related}

\input{sec/3_diagnosis}

\input{sec/4_method}

\input{sec/5_Discussion_Limination}

\input{sec/6_conclusion}

\section*{LLM Usage Statement}
We used ChatGPT (OpenAI) to assist with manuscript organization,
language editing, reference checking, and improving the clarity of
terminology, methodological descriptions, and experimental
interpretations. We used Claude Code (Anthropic) to assist with
code editing and experimental design discussions. All AI-assisted
code changes were reviewed and tested by the authors, and all
AI-assisted manuscript revisions were critically evaluated.
The research questions, core methodological contributions, and
mathematical claims were developed by the authors independently
of generative AI tools. The authors take full responsibility for
the experimental procedures, reported results, references,
scientific claims, and final manuscript.

\clearpage
\appendix
\setcounter{section}{0}
\setcounter{table}{0}
\setcounter{figure}{0}
\renewcommand{\thesection}{\Alph{section}}
\renewcommand{\thetable}{S\arabic{table}}
\renewcommand{\thefigure}{S\arabic{figure}}
\renewcommand{\theHsection}{S\Alph{section}}
\renewcommand{\theHtable}{S\arabic{table}}
\renewcommand{\theHfigure}{S\arabic{figure}}
\addtocontents{toc}{\protect\setcounter{tocdepth}{1}}
\makeatletter
\def\cvprsect#1{\cvprsection[#1]{\texorpdfstring{\hskip -1em.~}{}#1}}
\setlength{\@fptop}{0pt}\setlength{\@dblfptop}{0pt}
\makeatother
\maketitlesupplementary

\noindent This supplement gives the experiments, protocols and statistics behind the main paper. \Cref{sec:s_warp,sec:s_data} ask whether the gap to copy is a registration artifact and document the data and training. \Cref{sec:s_peers,sec:s_energy} ask whether the generators' loss to copy can be repaired, by averaging samples, by a second encoder or pixel scores, or by scoring sample sets. \Cref{sec:s_lowdata,sec:s_design,sec:s_resolution} cover the low-data study, design checks and resolution analyses, and \cref{sec:s_deeper,sec:s_encoder,sec:s_compute} cover deeper-level forecasting, a second encoder and compute. \Cref{sec:s_tumour} checks how much tumor signal the forecast features keep and reports the first pathologist reading, and \cref{sec:s_reader2} reports the second, and \cref{sec:s_ci} collects the paired confidence intervals.

Throughout, SS is the skill score~\cite{murphy1988skill} against copying CONCH~\cite{lu2024conch} tokens (Eq.~2 of the main paper), with errors averaged within slides and then across slides. Positive SS indicates improvement over copy. In tables that rank forecasts, shading marks the \colorbox{first}{best}, \colorbox{second}{second} and \colorbox{third}{third} per column, or per row in the upper panel of \cref{tab:s_lowdata}, and only the best when at most three forecasts compete. We report paired 95\% bootstrap confidence intervals (\cref{sec:s_ci}).

The input-agnostic null predictor uses the CONCH tokens of a randomly selected pair $j$ from another slide to forecast pair $i$: $\hat{\mathbf{t}}_{z+1}^{(i)}=\mathbf{t}_z^{(j)}$. For a single 3D test biopsy, $j$ is sampled from other tissue columns of that biopsy.

\begingroup
\setcounter{tocdepth}{1}
\setlength{\parskip}{0pt}
\small
\renewcommand{\numberline}[1]{\makebox[1.7em][l]{#1.}}
\tableofcontents
\endgroup
\medskip

\section{Registration and the copy baseline}
\label{sec:s_warp}

\noindent Copy is the reference of every score in the main paper, so we first ask whether its error comes from misaligned sections (Sec.~3.2 of the main paper), in which case a forecaster could beat copy merely by correcting the alignment.
\input{tables/s4_warpcopy}

Our pairs are already registered deformably at slide level (\cref{sec:s_data}), so we test the residual misalignment on top of that registration.
We warp section $z$ onto the true section $z{+}1$ with an affine ECC alignment~\cite{evangelidis2008ecc} or with DIS optical flow~\cite{kroeger2016dis} smoothed by a Gaussian of $\sigma{=}4$ or 8 pixels, and then copy it.
\Cref{tab:s_warp} shows that the residual shift is 2 to 3.4 pixels.
Correcting it raises the pixel-MSE skill score by up to $+0.31$ but changes the CONCH~\cite{lu2024conch} token skill score~\cite{murphy1988skill} by only $-0.009$ to $+0.011$.
These results suggest that residual misalignment is not the dominant source of copy's error in CONCH~\cite{lu2024conch} token space. \ours outperforms all evaluated warp-copy controls by $0.30$--$0.32$ SS.
A pixel-space score would thus credit a forecaster for alignment alone, which is one more reason to score forecasts on tokens.

\section{Data preprocessing and training}
\label{sec:s_data}

\noindent This section gives the data, registration and training details behind Sec.~4.1.1 of the main paper, and a cosine version of the score that ignores token length.
\paragraph{Serial pairs.}
COBRA~\cite{cobra,cobradata} is a public dataset released by Radboud University Medical Center under the CC BY-NC-SA 4.0 license, and we use it for non-commercial research only.
In each slide we find tissue pieces by Otsu thresholding~\cite{otsu1979threshold} at 7.76\,\textmu m per pixel and match pieces of adjacent sections with SIFT~\cite{lowe2004sift} features and a RANSAC~\cite{fischler1981ransac} similarity.
A match is kept with at least 12 inliers and a mask overlap of at least 0.45.
Matched pieces are registered in SimpleITK~\cite{yaniv2018simpleitk}, first rigidly and affinely at 3.88\,\textmu m and then with a B-spline~\cite{rueckert1999ffd} at 1.94\,\textmu m.
After a SIFT initialization, the rigid, affine and B-spline stages maximize the correlation of gray values inside the dilated tissue mask of the fixed section over a three-level pyramid, and the cubic B-spline places one control interval per 0.6\,mm of the crop, between 4 and 12 per side.
The median landmark error falls from 7.6\,\textmu m after initialization to 5.7\,\textmu m after the affine stage and 3.6\,\textmu m after the B-spline stage (90th percentile 6.6\,\textmu m).
The landmarks are SIFT~\cite{lowe2004sift} matches at 1.94\,\textmu m that pass a ratio test of 0.8 and a mutual nearest-neighbor check and lie within 150\,\textmu m after the affine stage.
The registration stages use gray values only, but the initialization uses separate SIFT matches at 3.88\,\textmu m, so the landmarks are not fully independent of it, and these errors are taken over the 2{,}283 pairs with at least 5 landmarks, before quality control.
Quality control removes a pair whose pieces share fewer than 25 SIFT inliers at 3.88\,\textmu m, that has fewer than 8 landmarks, whose median landmark error after the B-spline stage exceeds 10\,\textmu m, cannot be measured or exceeds 1.5 times the affine error plus 1\,\textmu m, whose correlation after a Gaussian blur of 15\,\textmu m falls below 0.5, or whose registration fails.
After quality control 1{,}998 of 2{,}390 pairs remain, 1{,}469 of them for training, 178 for validation and 351 for testing.
Serial groups are short: among the registered pairs we use, after flagged pairs are removed, 1{,}936 of the 1{,}967 serial groups (98.4\%) hold only two sections and the other 31 chain three consecutive registered sections, so the archive supports pairs rather than longer stacks.
\paragraph{Patches and split.}
We cut non-overlapping $256{\times}256$ patches at $0.97$\,\textmu m per pixel (248\,\textmu m) from the registered pairs and keep those in which the tissue masks of both sections overlap on more than half of the patch and disagree on less than 20\% of it, a test of where tissue is present, not of how it looks.
Registration keeps one section of each pair fixed, chosen by SIFT confidence, and warps the other section onto it.
Training uses both directions, so in half of the training samples the input is the warped section, whose deformation was computed with the target.
Unless explicitly stated otherwise, our main-paper skin results and corresponding supplementary analyses therefore forecast the warped section from the fixed one (direction 0: 1{,}000 validation and 4{,}000 test forecasts), so the input at test time is never deformed; selected supplementary sensitivity analyses and training-time diagnostics use both directions (2{,}000 validation or 8{,}000 test directed forecasts), as noted in each section or table.
The reverse direction gives nearly the same scores: on the test pairs \ours scores 0.305 from the fixed section and 0.308 from the warped one.
The ranking of the forecasters is the same in both directions (\texttt{dirsplit\_test.csv} in the released results).
The tissue masks only decide which patches are kept and scored, and they never change an input pixel.
On the 3D biopsy, whose plane order is known, the seven-spacing \ours of \cref{sec:s_deeper} scores 0.238 forward and 0.230 back at 18\,\textmu m, a gap of 0.008.
The learned $\Delta z$ embedding for the unrecorded skin spacing (Sec.~3.4 of the main paper) is shared by both prediction directions, whereas each known spacing in the 3D volumes has its own embedding.
We split by patient (70/10/20).
The training split holds 129{,}408 patch pairs from 365 patients, the validation split 13{,}359 from 51 patients and the test split 31{,}014 from 107 patients.
We evaluate on fixed subsets of 1{,}000 validation and 4{,}000 test pairs, the ones reported in Sec.~4.1.1 of the main paper.
No stain normalization is applied.
\paragraph{CONCH tokens.}
Each patch is resized to 448 pixels with bilinear antialiasing and normalized with the CLIP~\cite{radford2021clip} mean and standard deviation.
The CONCH~\cite{lu2024conch} ViT-B/16~\cite{dosovitskiy2021vit} trunk gives $28{\times}28$ tokens of dimension 768, which we L2-normalize one by one and then average-pool over $2{\times}2$ neighbors into the $14{\times}14$ grid.
Predictions are scored without renormalization.
For UNI2-h~\cite{chen2024uni}, each patch is upsampled bicubically by a factor of 2 to $512{\times}512$ pixels and cut into four $256{\times}256$ tiles.
Each tile is resized to 224 pixels with bilinear antialiasing and normalized with channel means $(0.485, 0.456, 0.406)$ and standard deviations $(0.229, 0.224, 0.225)$, and its 1{,}536-dimensional CLS token, without L2 normalization, gives one cell of the $2{\times}2$ grid.
Models on these tokens standardize each dimension with training statistics, and all scores are computed on the raw tokens.
\paragraph{Ridge regression.}
Ridge regression predicts the change $\mathbf{t}_{z+1}-\mathbf{t}_z$ of each CONCH~\cite{lu2024conch} token from the $3{\times}3$ neighborhood of that token in section $z$.
Each token is first projected onto its 256 leading principal components, fitted on 3{,}000 training patches (90\% of the variance), and the neighborhood is zero-padded at the border, which gives 2{,}304 inputs.
One weight matrix and an unpenalized bias are shared by all 196 positions and fitted in closed form on 3M token rows sampled from 20{,}000 training patches in both directions.
The penalty is $\alpha$ times the mean eigenvalue of the input covariance, with $\alpha$ chosen from $10^{-4}$ to $100$ by the squared error on the validation pairs ($\alpha{=}10^{-3}$).
On UNI2-h~\cite{chen2024uni}, one $1{,}536{\times}1{,}536$ matrix shared by the four tiles maps each standardized tile token to its change (fitted on 60{,}000 training pairs in both directions; $\alpha{=}0.01$, the smallest value tried), while the learned transformer projects the 1{,}536-dimensional tokens to width 512.
\paragraph{Cosine score.}
Squared error is sensitive to token magnitude, and \ours tends to underestimate the magnitude of tissue changes (Sec.~3.3 of the main paper).
We therefore replace the squared distance of each token in Eq.~2 of the main paper by one minus its cosine to the true token, which ignores length, and form the score from slide means in the same way.
On both directions of the test pairs (8{,}000 directed forecasts), ridge regression scores 0.151, DINO-Foresight~\cite{karypidis2025dinoforesight} 0.243, \ours without 3D pretraining 0.249, \ours 0.250 and the direct transformer 0.266, and null scores $-2.34$.
\ours has a higher mean cosine than copy on each of the 139 test slides.
On both directions of the validation pairs (2{,}000 directed forecasts), SD1.5-ControlNet~\cite{rombach2022ldm,zhang2023controlnet} scores $-1.23$ and the SD1.5 VAE reconstruction of the true adjacent section $-0.09$, both below copy as under the squared error.
\paragraph{3D volumes.}
PCa\_Bx\_3Dpathology~\cite{xie2022otls,xie2023pcadata} provides open-top light-sheet~\cite{glaser2017otls} volumes of prostate biopsies at 0.896\,\textmu m isotropic resolution with a nuclear and an eosin channel.
We render each plane as pseudo-H\&E by Beer--Lambert false coloring~\cite{giacomelli2016virtual} with fixed per-biopsy intensity statistics and crop $256{\times}256$ patches without resampling.
Each pixel is rendered as $\exp(-2.5\,(n\,\mathbf{h}+e\,\mathbf{e}))$ with $\mathbf{h}=(0.17,0.27,0.105)$ and $\mathbf{e}=(0.05,1.0,0.54)$, where $n$ and $e$ are the nuclear and eosin intensities minus the median of the background voxels, divided by 0.3 and 2.5 times the distance from that median to the 99th percentile of the tissue voxels of the biopsy.
Pairs at $\Delta z$ of 1, 5, 20 and 50 planes (0.896, 4.48, 17.92 and 44.8\,\textmu m, rounded to 0.9, 4.5, 18 and 45\,\textmu m in the main paper) are kept when tissue covers more than half of both planes and of planes 10 beyond each, when white background covers at most 60\%, and when the plane lies at least 30 planes from the volume border.
Four training biopsies give 100k pairs (25k per $\Delta z$), validation and test 8k each.
The training biopsies are c008\_F, c014\_D, c017\_D and c031\_B, the validation biopsy is c039\_C and the test biopsy is c027\_E.
\paragraph{Training.}
\ours is a 6-layer, 8-head pre-norm transformer of width 512.
A linear layer maps each of the 196 CONCH~\cite{lu2024conch} tokens of section $z$ from 768 to 512 channels, a learned position embedding and the learned embedding of $\Delta z$ are added to every token, and a linear head maps the output back to 768 channels.
The skin pairs share one $\Delta z$ embedding, so on skin it acts as a domain offset rather than as a spacing input, and fine-tuning on skin starts from all weights of 3D pretraining, the trained head included, so only 3D pretraining starts exactly from copy.
We train with AdamW~\cite{loshchilov2019adamw} at a learning rate of $3{\times}10^{-4}$, weight decay 0.05, dropout 0.1 and batch size 256, with 1{,}000 warm-up steps, cosine decay and bfloat16 on one NVIDIA A100 GPU.
Pretraining on the 3D volumes runs for 30k steps (about 1.8\,h), and we keep the step-7k checkpoint, which has the best validation SS.
Fine-tuning on skin runs for 30k steps (about 1.0\,h) and keeps the best validation checkpoint.
\Cref{tab:s_compute} compares these costs with those of the other methods.
Low-data runs evaluate every 500 steps and stop after 6 without improvement.

\section{Peer adaptations and checkpoints}
\label{sec:s_peers}

\begin{figure}[t]
\centering
\includegraphics[width=\linewidth]{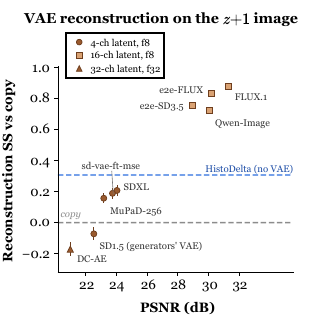}
\vspace{-2em}
\caption{\textbf{A generator that meets its training target, the SD1.5 VAE~\cite{rombach2022ldm} latent of the adjacent section, scores below copy.} Reconstructions of the true adjacent section by nine pretrained VAEs~\cite{rombach2022ldm,stability2022ftmse,podell2024sdxl,xiang2026mupad,wu2025qwenimage,bfl2024flux,leng2025repae,chen2025dcae}, scored on CONCH~\cite{lu2024conch} tokens with 95\% CIs over slides (gray dashed line: copy).}
\label{fig:s_vae}
\vspace{-0.6em}
\end{figure}

\noindent This section describes how we ran the four generator settings of Sec.~3.2 of the main paper, asks whether averaging samples, rescaling, a second encoder or pixel scores repairs their loss to copy, and tests how much of the target a generator latent can hold.
\paragraph{Code and initialization.}
All four generator settings use the official CEKWorld~\cite{kong2026cekworld} code without changes to its model classes.
They start from Stable Diffusion~1.5~\cite{rombach2022ldm}, the ControlNet~1.1 canny branch~\cite{zhang2023controlnet} and the CLIP~\cite{radford2021clip} ViT-L/14~\cite{dosovitskiy2021vit} text encoder, and train 872M trainable parameters (out of 1{,}428M total) with AdamW~\cite{loshchilov2019adamw} at a learning rate of $10^{-5}$.
We replace the PyTorch Lightning~\cite{falcon2019lightning} trainer by a plain loop with bfloat16 autocast, gradient checkpointing~\cite{chen2016checkpointing} and fused attention, which leave the computation unchanged.
\paragraph{Inputs.}
Each peer reads the $256{\times}256$ H\&E patch of section $z$ at $0.97$\,\textmu m per pixel as its ControlNet hint and generates the $256{\times}256$ patch of section $z{+}1$ through the $4{\times}32{\times}32$ SD latent.
Training uses both directions of every pair and eight dihedral flips shared by input and target.
\paragraph{Variants.}
\emph{SD1.5-ControlNet} uses a constant text prompt and no auxiliary loss, which equals the first CEKWorld~\cite{kong2026cekworld} stage.
\emph{CEKWorld 2D} trains on the skin pairs as two-step sequences, the input section itself at gap 0 and its neighbor at a gap of 4 planes of the 3D volumes (3.6\,\textmu m).
The archive does not record the gap between adjacent skin sections, so this gap is written into CEKWorld's~\cite{kong2026cekworld} time prompt in the same units as for CEKWorld 3D~\cite{kong2026cekworld}, and training uses both auxiliary losses in the published stage schedule.
Every training and test pair carries this same prompt, so its value acts as a fixed label that the model learns on skin.
\emph{CEKWorld 3D} trains on sequences of five planes from the prostate volumes of \cref{sec:s_data}, a source plane followed by the planes at gaps of 1, 5, 20 and 50 planes, with the time prompt set to $\Delta z$ in planes, and is applied to skin without fine-tuning.
\emph{CEKWorld 3D fine-tuned} starts from the final CEKWorld 3D~\cite{kong2026cekworld} weights and trains on the skin pairs exactly as CEKWorld 2D~\cite{kong2026cekworld}, with two seeds.
\paragraph{Budget and checkpoints.}
Every peer sees the same 480k image updates; for CEKWorld 2D and fine-tuned CEKWorld 3D, two-step sequences pair each input with itself at gap 0 and with its neighbor, so half (240k) of those target frames are identity ($\Delta z{=}0$) frames.
SD1.5-ControlNet~\cite{rombach2022ldm,zhang2023controlnet} is taken at this point (step 7{,}500, batch 64).
CEKWorld 2D and 3D~\cite{kong2026cekworld} run 14 epochs in the published stage schedule, 6 epochs without the auxiliary losses and then 4 with each of the two, and we score snapshots after epochs 2, 5, 9 and 13 on the validation pairs.
For CEKWorld 2D~\cite{kong2026cekworld} we report the best snapshot (epoch 9, $-2.63$, while the others score $-3.03$ to $-3.23$), but we sampled both directions of the held-out test pairs (8{,}000 forecasts) with the final snapshot of each seed, which scores $-2.92$ for this seed ($-3.03$ on validation) and $-2.43$ for the second, whose best snapshot it is ($-2.50$ on validation).
For CEKWorld 3D~\cite{kong2026cekworld} we report the final snapshot with the better of two gap prompts, 4 planes or 3.6\,\textmu m ($-2.46$), which lies between the trained gaps of 1 and 5 planes, rather than the trained gap of 20 planes or 18\,\textmu m ($-3.46$).
For the fine-tuned CEKWorld 3D~\cite{kong2026cekworld} we report the final snapshot of each seed with guidance 1, which validation favors over 9: $-0.95$ and $-1.47$, against $-3.39$ and $-3.20$ with guidance 9 and $-3.60$ to $-3.19$ for the earlier snapshots.
On both directions of the held-out test pairs (8{,}000 forecasts), the final snapshots of the two seeds score $-0.93$ (against $-0.92$ in direction 0 in Tab.~2 of the main paper) and $-1.43$.
Selecting on validation can only raise the peers' scores, and every snapshot reported here lies below copy.
We train one run per peer, plus a second seed of CEKWorld 2D~\cite{kong2026cekworld} and of the fine-tuned CEKWorld 3D~\cite{kong2026cekworld}. We do not sweep hyper-parameters beyond the published settings, so a larger tuning budget could improve the peers.
An exact forecast of the SD~\cite{rombach2022ldm} VAE~\cite{kingma2014vae} latent, the reconstruction of the true adjacent section, scores $-0.07$ (\cref{fig:s_vae}).
\paragraph{Sampling and scoring.}
We sample one forecast per input with 50 DDIM steps~\cite{song2021ddim} and $\eta{=}0$, a fixed seed, and classifier-free guidance~\cite{ho2022cfg} of 9 for CEKWorld 2D and 3D~\cite{kong2026cekworld}, where guidance 1 scores no higher ($-3.03$ and $-3.04$ at the final snapshot), and of 1 for the fine-tuned CEKWorld 3D~\cite{kong2026cekworld}. Note that the published CEKWorld training loop does not apply unconditional classifier-free guidance dropout, and CEKWorld 2D at epoch 9 was evaluated only at the published guidance 9 (while guidance 1 and 9 were compared on final snapshots).
The decoded image is clamped, stored as 8-bit RGB and encoded by CONCH~\cite{lu2024conch} exactly as the real sections are, so copy, the peers and the real target pass through the same path.
\input{tables/s7_ensemble}

\paragraph{Averaging samples.}
A squared error charges a stochastic forecast for its variance, so a single sample scores below the mean of the generator's forecasts.
We therefore draw eight samples per validation pair from each generator with the settings above and score two averages (\cref{tab:s_ensemble}). At $K{=}1$, SD1.5-ControlNet~\cite{rombach2022ldm,zhang2023controlnet} reads $-1.23$, against $-1.22$ for the first sample alone in Tab.~2 of the main paper.
In expectation, the squared error of the mean of $K$ samples is the squared bias of the generator's mean forecast plus $1/K$ of its variance, so $(8\,\mathrm{SS}_8-\mathrm{SS}_1)/7$ estimates the score of infinitely many samples without bias.
Averaging tokens raises every generator, yet the extrapolation stays below copy, at best $-0.19$ for the fine-tuned CEKWorld 3D~\cite{kong2026cekworld}, so the gap to copy is a bias of the generators' mean forecast and not only the noise of single samples.
Averaging the images instead blurs them and lowers three of the four generator settings, leaving CEKWorld 2D~\cite{kong2026cekworld} unchanged at eight samples. The average that helps is taken on tokens, where \ours regresses its forecast directly.
Rescaling the predicted changes toward copy with validation-fitted factors (Sec.~4.1.1 of the main paper) raises all four generator settings above copy, but none above ridge regression.
In Fig.~2 of the main paper, lines link copy to 40 pairs shared by all methods. Six CEKWorld 3D~\cite{kong2026cekworld} pairs lie above the plotted range. Tab.~1(b) of the main paper reports the off-direction error of these methods and of the direct transformer.

\noindent\emph{Notation for Fig.~8 of the main paper.} In columns 1--2 the 20 tokens of largest true change are outlined. Columns 3--6 show the change on the CONCH~\cite{lu2024conch} $14{\times}14$ grid, and the generators' images are re-encoded by CONCH. In each prediction panel the method's own 20 highest-change tokens are outlined, solid white when within one token of a true top-20 token and dashed red otherwise. Tags give the hits out of 20 and the Spearman $\rho$ with the true change. Each prediction panel has its own color range, so colors show where change is placed, not how much. Columns 7--8 share one error scale and report the per-pair skill score~\cite{murphy1988skill}. The fine-tuned CEKWorld 3D's per-pair skill scores range from $-1.6$ to $-2.6$.

Fig.~8 of the main paper shows four skin validation pairs, selected from full-tissue pairs to illustrate large differences between \ours and fine-tuned CEKWorld 3D in pairwise SS, change-ranking correlation, and top-20 localization hits (illustrative rather than average performance).
Across the four pairs, \ours scores 14 to 18 hits of 20 and the fine-tuned CEKWorld 3D~\cite{kong2026cekworld} 2 to 8.
\paragraph{Scores with a second encoder.}
To check that the verdict does not hinge on CONCH~\cite{lu2024conch} as the judge, we encode the same images of the 1{,}000 validation pairs, both sections and the first sample of each generator, with UNI2-h~\cite{chen2024uni} as in \cref{sec:s_data}, and score them with the skill score of the main paper.
SD1.5-ControlNet~\cite{rombach2022ldm,zhang2023controlnet} scores $-1.95$, CEKWorld 2D~\cite{kong2026cekworld} $-3.06$, CEKWorld 3D~\cite{kong2026cekworld} $-2.53$ and CEKWorld 3D fine-tuned $-1.80$ ($-2.18$ for its second seed), all below copy, as with CONCH~\cite{lu2024conch}.
SD1.5-ControlNet ($-1.95$) and fine-tuned CEKWorld 3D ($-1.80$) score above the null predictor ($-2.36$), whereas CEKWorld 2D ($-3.06$) and CEKWorld 3D ($-2.53$) do not; all four still fall well below copy.
Ridge regression, DINO-Foresight~\cite{karypidis2025dinoforesight}, \ours and \ours without 3D pretraining, trained on UNI2-h~\cite{chen2024uni} tokens, score 0.329, 0.308, 0.299 and 0.299 on these pairs, and \cref{tab:principle} reports the first three on the test pairs.
\paragraph{Scores in pixels.}
To check that the verdict does not hinge on the token space, we score the same samples in pixels (\cref{tab:s_pixel}), by the squared error of RGB values and by LPIPS~\cite{zhang2018lpips}.
One sample of every generator scores below copy on both, from $-0.46$ to $-6.76$ in squared pixel error.
Averaging the eight images lifts SD1.5-ControlNet~\cite{rombach2022ldm,zhang2023controlnet} ($+0.10$) and the fine-tuned CEKWorld 3D~\cite{kong2026cekworld} ($+0.21$) above copy in squared pixel error, but blurring copy with a Gaussian of 1 to 4 pixels scores $+0.21$ to $+0.40$, since a squared error rewards blur.
LPIPS, which penalizes blur, places every sample, every average and every blurred copy below copy.
\input{tables/s8_pixel}

\paragraph{VAE reconstructions.}
For \cref{fig:s_vae}, each VAE encodes the true adjacent section at its native $256{\times}256$ pixels, the resolution at which the peers generate, to the mode of its posterior in 32-bit precision and decodes it, and the image is scored like the peers' forecasts above.
The score rises with latent channels and falls with spatial compression (f8 \vs f32), and \ours ($+0.31$) uses no VAE.

\paragraph{What the latent can hold.}
To test what the latent can hold, we optimize an offset to the FLUX.1~\cite{bfl2024flux} latent of section $z$ so that the CONCH~\cite{lu2024conch} tokens of the decoded image match a target token map, with Adam~\cite{kingma2015adam} for 200 steps at a learning rate of 0.05, on the first 256 validation pairs.
With the forecast of \ours without 3D pretraining as the target, the decoded image scores $+0.27$, and with the true adjacent-section tokens $+0.90$.
For the true adjacent-section tokens, the 4-channel SD1.5~\cite{rombach2022ldm} latent reaches $+0.78$ the same way, against $+0.07$ for its reconstruction ($-0.07$ on both directions of the 1{,}000 pairs, \cref{fig:s_vae}).

\section{Generators scored as sample sets}
\label{sec:s_energy}

\noindent This section asks whether the generators beat copy when their samples are scored as a set rather than one at a time.
\input{tables/s11_energy}

Sec.~3.2 of the main paper evaluates individual generator samples, while \cref{tab:s_ensemble} evaluates the mean of up to eight samples as a point forecast under squared error.
\Cref{tab:s_energy} instead scores the eight samples of each validation pair as one forecast distribution with the energy score~\cite{gneiting2007scoring}, a proper score for multivariate forecasts, in its fair form for finite ensembles~\cite{ferro2014fair}:
\begin{equation}
\mathrm{ES}=\frac{1}{K}\sum_{j=1}^{K}\lVert\mathbf{x}_j-\mathbf{y}\rVert-\frac{1}{2K(K-1)}\sum_{j\neq k}\lVert\mathbf{x}_j-\mathbf{x}_k\rVert,
\end{equation}
with $K{=}8$ samples $\mathbf{x}_j$ and the true tokens $\mathbf{y}$ of section $z{+}1$.
Copy and \ours give one forecast each, so their ES is the distance of that forecast to $\mathbf{y}$.
SD1.5-ControlNet~\cite{rombach2022ldm,zhang2023controlnet} and the fine-tuned CEKWorld 3D~\cite{kong2026cekworld} score above copy, and CEKWorld~\cite{kong2026cekworld} 2D and 3D below. We note that the two positive-ESS settings (SD1.5-ControlNet and fine-tuned CEKWorld 3D) were sampled at guidance 1, whereas the two negative-ESS settings (CEKWorld 2D and 3D) used guidance 9.
For all four, a sample lies on average 1.40 to 1.92 times as far from the truth as copy, so the two beat copy only because the energy score credits the spread of their samples.
Copy with isotropic noise added, eight samples $\mathbf{x}+r\,\mathbf{u}_j$ with $\mathbf{u}_j$ uniform on the unit sphere, scores $+0.293$ when $r$ is the norm of the true change of each pair, which no forecaster can know, and $+0.290$ when $r$ is the mean norm of the change over the skin training pairs.
Both exceed the two generators, and the first equals $1-1/\sqrt{2}$: in $150{,}528$ dimensions the noise samples are orthogonal to each other and to the true change, so each lies $\sqrt{2}$ times as far from the truth as copy and the spread term subtracts half of that distance.

\section{Low-data study at every fraction}
\label{sec:s_lowdata}

\noindent This section asks whether the lead of \ours with few training patients (Sec.~4.1.2 of the main paper) holds at every fraction and in every draw.
\Cref{tab:s_lowdata} lists every training fraction behind Fig.~5 of the main paper.
At 1--2\%, \ours has a higher point estimate than the rescaled direct transformer in all eight draws, with statistically significant leads of 0.005 to 0.012 in seven of the eight draws and no statistically significant difference in the first 1\% draw ($\Delta\mathrm{SS}=+0.0028$, 95\% CI $[-0.0003,\,0.0059]$).
Against DINO-Foresight~\cite{karypidis2025dinoforesight}, trained on the same draws and rescaled the same way, \ours leads by 0.003 to 0.009 in seven of the eight draws and shows no statistically significant difference in the first 1\% draw ($\Delta\mathrm{SS}=-0.0009$, 95\% CI $[-0.0043,\,0.0022]$).
Pooled over the four draws of each fraction, \ours, unscaled, leads rescaled DINO-Foresight~\cite{karypidis2025dinoforesight} by 0.0041 (95\% CI $[0.0017,\,0.0064]$) at 1\% and 0.0055 ($[0.0036,\,0.0071]$) at 2\%, the rescaled direct transformer by 0.0070 ($[0.0047,\,0.0092]$) and 0.0089 ($[0.0071,\,0.0105]$), and the rescaled direct transformer with 3D pretraining by 0.0097 ($[0.0077,\,0.0116]$) and 0.0109 ($[0.0092,\,0.0126]$). These pooled intervals resample the 139 test slides over the fixed four training draws (capturing test-slide uncertainty rather than resampling training patients).
From 5\% on, the rescaled direct transformer leads in three of the four 5\% draws, by 0.003 to 0.004, shows a small $+0.0009$ advantage for \ours in the first draw and leads in every draw at 10\% and 20\%, by 0.008 and 0.012 on average.
Rescaled the same way, \ours gains at most 0.006 at 1\% ($\alpha$ of 0.87 to 0.89), while the direct transformer gains 0.12 to 0.14 ($\alpha$ of 0.55 to 0.58).
\ours without 3D pretraining gains 0.012 and 0.011 at 1\% and 2\% ($\alpha$ of 0.74 to 0.85), so rescaling does not close its gap: pooled over the 8 draws, \ours leads it by 0.081, and in every draw.
Panel (b) of \cref{tab:s_lowdata} crosses the residual start with 3D pretraining.
The direct transformer initialized by the same 3D pretraining, with its output layer re-initialized because the pretrained one outputs a change, gains 0.10 and 0.07 from rescaling ($\alpha$ of 0.59 to 0.68) and then trails \ours by 0.010 at 1\% and 0.011 at 2\%, in every draw.
After rescaling, 3D pretraining adds $+0.093$ and $+0.074$ to the residual start but $-0.003$ and $-0.002$ to the direct transformer.
Panel (b) also lists \ours pretrained with the depth order shuffled: each 3D pretraining pair keeps its input plane and its $\Delta z$, but its target is a fixed, randomly chosen plane of another pair at the same patch location of the same biopsy, so pretraining sees the same planes for the same number of steps without their order.
Rescaled, this model leads \ours without 3D pretraining by 0.065 pooled over the 8 draws at 1--2\%, against 0.081 for \ours, so most of the gain from 3D pretraining does not depend on the depth order.
\ours scores above the rescaled shuffled-order model in every draw, by 0.015 pooled.
At 1\% and 2\%, the shuffled-order model trails the rescaled direct transformer by 0.007 and 0.008 and the rescaled DINO-Foresight by 0.010 and 0.011, in every draw, and all four paired 95\% CIs exclude 0.
With all training patients, it scores 0.307, 0.0024 above \ours (0.305).
\input{tables/s1_lowdata}

\begin{figure}[t]
\centering
\includegraphics[width=\linewidth]{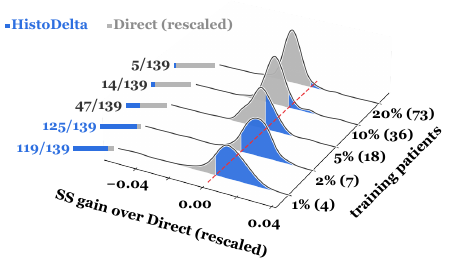}
\caption{\textbf{\ours wins more test slides than the rescaled direct transformer when training patients are scarce.} Each curve shows the per-slide skill-score~\cite{murphy1988skill} gain of \ours over the 139 test slides across training-set sizes (mean of 4 patient draws; scored on both directions of the 4{,}000 test pairs, 8{,}000 forecasts), with blue for its wins and bars for each model's share.}
\label{fig:s_lowdata}
\end{figure}

\Cref{fig:s_lowdata} breaks the comparison with the rescaled direct transformer down by test slide (scored on both directions of the 4{,}000 test pairs, 8{,}000 forecasts).
\ours wins 119 of the 139 test slides at 1\%, 125 at 2\% and 5 at 20\%.
Against ridge and against \ours without 3D pretraining, it is better on at least 137 of the 139 slides at every fraction.

\section{Design checks}
\label{sec:s_design}

\noindent This section checks the two design choices of \ours, the zero-initialized residual and depth-ordered 3D pretraining.
\Cref{tab:s_design} gives the output-head check behind Sec.~3.3 of the main paper, and the 3D-pretraining check behind Sec.~4.2 is given below and, at every fraction, in \cref{tab:s_lowdata}.
After 500 steps on 5\% of the skin training patients, the zero-initialized residual reaches validation SS $=0.169$, a default-initialized residual $0.021$ and a direct transformer predicting the full next state $0.013$ (run-time validation, scored in both directions of each pair, \cref{tab:s_design}).
The zero-initialized residual stays ahead after 1k steps and on the test set, where the three heads end within 0.006 of each other.
With 5\% of the patients (18) 3D pretraining adds $+0.038 \pm 0.014$ SS, from $0.224$ to $0.262$, positive in all 4 draws, and with 20\% (73) only $+0.005 \pm 0.001$, from $0.282$ to $0.287$ (test SS on both directions, 8{,}000 forecasts, mean over 4 patient draws).
\input{tables/s2_design}

\section{Spatial resolution and rescaling}
\label{sec:s_resolution}

\noindent This section asks whether the gain of \ours over ridge depends on the token grid, on rescaling or on the encoder.
We average-pool CONCH~\cite{lu2024conch} tokens to coarser grids and retrain ridge and \ours without 3D pretraining at each grid, scoring both directions of each COBRA~\cite{cobra,cobradata} test pair (8{,}000 forecasts, against the 4{,}000 of direction 0 in the main paper). At $14{\times}14$ ridge scores 0.216 and \ours 0.306, at $7{\times}7$ 0.157 and 0.237, and at $2{\times}2$ 0.129 and 0.157, so the advantage of the learned model over ridge shrinks from $+0.090$ to $+0.079$ and $+0.028$ as the grid coarsens (differences computed before rounding).
The $2{\times}2$ comparison uses a $1{\times}1$ ridge. A $3{\times}3$ ridge, the neighborhood used at the finer grids, scores 0.139 there, so the gain on this grid is $0.157-0.139=+0.018$, a difference from the $14{\times}14$ result ($+0.090$). This gain has no paired interval and the two 95\% intervals overlap (\cref{sec:s_ci}), so we report it without calling it a lead.
Numbers in the main paper are not rescaled unless marked as such, as for the direct transformer in Fig.~5 and the $\dagger$ entries of Tab.~2 of the main paper.
The least-squares slope of the true change on the predicted change ($1$ = change of the right size, $<1$ = over-confident) is 0.997, 0.976 and 0.959 for ridge and 0.987, 0.947 and 0.831 for \ours at the three grids, so the coarse-grid model is over-confident, and rescaling with a single validation-fitted $\alpha$ (0.99, 0.96 and 0.85) lifts its score to 0.306, 0.238 and 0.164. Ridge, rescaled the same way ($\alpha$ of 0.94 to 0.98), moves to 0.216, 0.158 and 0.129. Ridge is fitted on 20{,}000 training patches. Fitted on all 129{,}408 that the learned model sees, it scores 0.217 on test at $14{\times}14$, against 0.216.
For \ours itself (slope 0.98), the predicted change is 0.56 times as long as the true change (Sec.~3.3 of the main paper), consistent with the shrinkage expected under conditional-mean prediction.
On UNI2-h~\cite{chen2024uni} the \ours recipe overfits: within the same 30k-step budget, its 3D pretraining keeps the step-1k checkpoint and its fine-tuning on skin pairs stops at step 12.5k and keeps the step-2.5k checkpoint, and it scores 0.289, 0.033 [0.028, 0.038] below ridge.
Without 3D pretraining, early stopping ends training at step 14k and keeps the step-4k checkpoint, which scores 0.287, so 3D pretraining adds 0.0025 [0.0002, 0.0052] on UNI2-h.
Rescaled on validation ($\alpha{=}0.93$, with test slopes of 0.902 for \ours and 0.947 for ridge measured on both directions, 8{,}000 forecasts, and an unscaled direction-0 ridge score of 0.322), \ours without 3D pretraining reaches 0.289, 0.034 below ridge rescaled the same way (0.323), while DINO-Foresight~\cite{karypidis2025dinoforesight}, also rescaled ($\alpha{=}0.77$), reaches 0.332, 0.009 above it.

\section{Deeper-level spacings}
\label{sec:s_deeper}

\noindent This section explains why pathologists order deeper levels, gives the details behind the deeper-level test of Sec.~4.1.2 of the main paper, and reports how well the forecasters rank where tokens change within a pair, on skin and on the held-out biopsies.
\input{tables/t2_principle}

\input{tables/s6b_sixfold}

\input{tables/s10_compute}

\paragraph{Deeper levels in practice.}
Subtyping basal-cell carcinoma from one level disagreed with a four-level diagnosis in 16.5\% of cases~\cite{vandelft2020bcc}, and in biopsies of superficial basal-cell carcinoma, four deeper levels revealed a more aggressive component in 14\% of patients~\cite{elsharouni2022think}.
In one dermatopathology service deeper levels were ordered for 10.4\% of small biopsies and helped the diagnosis in 34.6\% of those~\cite{mudaliar2016changing}.
Four extra levels cost 10--15 minutes of technician time and 15--20 euros~\cite{elsharouni2022think}.
\paragraph{Deeper-level test.}
 For the deeper-level test in Sec.~4.1.2 of the main paper, we build 3D pairs at 112, 223 and 335 planes (100, 200 and 300\,\textmu m) from the same biopsies and with the same rules as in \cref{sec:s_data}, which still yield 25k training pairs per spacing and 2k validation and 2k test pairs, and train \ours on these three and the four pretraining spacings with the recipe of the 3D model in the main paper, choosing the checkpoint on validation.
On the 3D test biopsy of \cref{sec:s_data} it beats ridge regression at every new spacing: 0.317 against 0.287 at 100\,\textmu m, 0.349 against 0.318 at 200\,\textmu m and 0.380 against 0.344 at 300\,\textmu m (the first column of \cref{tab:s_sixfold}).
As the spacing grows, the null predictor approaches copy, from $-0.42$ at 100\,\textmu m to $-0.09$ at 300\,\textmu m.
On this biopsy, the repeated 45\,\textmu m model (row Repeated of \cref{tab:s_sixfold}, applied 2, 4, and 7 times for $\approx$90, 179, and 314\,\textmu m) scores 0.333, 0.357 and 0.347 at the three spacings. Averaged over the six held-out biopsies of \cref{tab:s_sixfold}, it shows no detectable difference from \ours at 100 and 200\,\textmu m and trails it by 0.024 SS at 300\,\textmu m.
On the single test biopsy c027\_E, applying the 45\,\textmu m model two and four times (about 90 and 179\,\textmu m) matches direct prediction at those spacings within 0.004 SS (intervals including zero); six-fold comparisons at 100, 200, and 300\,\textmu m are collected in \cref{tab:s_depth_ci_key}.
From 4.5\,\textmu m upward, the seven-spacing model trails the 3D model of the main paper by 0.005 to 0.011 and still beats ridge regression.
Because this test set is one biopsy, its CIs in \cref{sec:s_ci} resample its 74 to 82 tissue columns and not patients.
Optical blur in the light-sheet volumes may affect the measured changes.
\paragraph{Within-pair ranking.}
Within a pair, we rank where the tokens change by the Spearman correlation of predicted and true change size over the tokens that cover tissue in both sections, and report its median over pairs.
Two cues computed from section $z$ alone serve as references: a token's mean distance to its four neighbors, and the change that a $3{\times}3$ Gaussian smoothing makes to it.
On the 4{,}000 skin test pairs \ours reaches 0.485, the direct transformer 0.478 and DINO-Foresight~\cite{karypidis2025dinoforesight} 0.468, against 0.344 for ridge regression and 0.228 for the better input-only cue. The paired differences among the three forecasters are $+0.007$ [0.004, 0.010] (\ours minus direct), $+0.017$ [0.012, 0.021] (\ours minus DINO-Foresight) and $+0.010$ [0.005, 0.012] (direct minus DINO-Foresight).
On the held-out biopsy c027\_E (first column of \cref{tab:s_sixfold}), \ours beats the better input-only cue at every spacing, by 0.13 to 0.26, and the repeated model at 300\,\textmu m, by 0.076 [0.047, 0.103].
It trails ridge regression at 100 and 300\,\textmu m, by 0.014 and 0.022, and the repeated model at 100\,\textmu m, by 0.041, and these CIs exclude zero.
At 200\,\textmu m it shows no detectable difference from ridge regression ($-0.012$ [$-0.025$, 0.002]) or the repeated model ($-0.007$ [$-0.025$, 0.010]).

To test whether these results depend on the test biopsy, we hold out each of the six biopsies in turn (\cref{tab:s_sixfold}).
For each test biopsy, the checkpoint and the ridge penalty are chosen on the next biopsy in the order of \cref{tab:s_sixfold} (the first one for the last), and \ours, the 45\,\textmu m model and ridge regression are trained on the other four, with the pair rules, sample sizes and recipe of the deeper-level test above. Only the random draws of the pairs differ, one per fold for training and one per biopsy for validation and testing.
The first column reuses the split, models and scores of the deeper-level test above, and running it again through the six-fold code reproduces them exactly.
The mean over the six biopsies comes with a 95\% CI from 1{,}000 resamples of the biopsies.
\ours beats ridge regression on average at every spacing and on all six biopsies at 100\,\textmu m. On c008\_F the two are on par, at $-0.005$ for 200\,\textmu m and $-0.010$ for 300\,\textmu m, and on c031\_B at 300\,\textmu m, at $+0.009$.
Applied repeatedly, the 45\,\textmu m model shows no detectable difference from \ours on average at 100 and 200\,\textmu m and trails it at 300\,\textmu m on five of the six biopsies.
Across pairs, \ours ranks the pairs by change size with a Spearman correlation of 0.24 to 0.39 on average, and ridge regression and the repeated model are on par with it at every spacing, differing by at most 0.03 and 0.06 on average.
Within a pair, it beats the better input-only cue on every biopsy at every spacing, by 0.19 to 0.23 on average, while ridge regression shows no detectable difference from it at 100\,\textmu m and ranks the tokens better on every biopsy at 300\,\textmu m and on five of the six at 200\,\textmu m, and the repeated model better at 100 and 200\,\textmu m on every biopsy.

\section{Two pathology encoders}
\label{sec:s_encoder}

\noindent This section asks whether the ranking of the forecasters depends on the pathology encoder (Sec.~4.2 of the main paper) or on the training seed, and the UNI2-h~\cite{chen2024uni} resolution analysis is in \cref{sec:s_resolution}.
\Cref{tab:principle} compares three forecasting architectures across two frozen pathology encoders, CONCH~\cite{lu2024conch} and UNI2-h~\cite{chen2024uni}.

\paragraph{Training seeds.}
We retrain \ours, the direct transformer and DINO-Foresight~\cite{karypidis2025dinoforesight} on CONCH~\cite{lu2024conch} with torch seeds 1 and 2. Seed 0 gives the reported runs, and \ours reseeds only its skin stage.
Over the three seeds \ours scores 0.3047 to 0.3053, DINO-Foresight~\cite{karypidis2025dinoforesight} 0.2942 to 0.2993 and the direct transformer 0.3189 to 0.3192.
\ours leads DINO-Foresight~\cite{karypidis2025dinoforesight} in every seed, by 0.005 to 0.011, and trails the direct transformer by 0.014 in every seed.

\section{Model size and compute}
\label{sec:s_compute}

\noindent This section gives the cost behind the comparison of model size and speed in Sec.~4.1.1 of the main paper.
\Cref{tab:s_compute} lists the size and cost of every method in Tab.~2 of the main paper.
\ours and the direct transformer share one architecture.

\section{Tumor in the adjacent section}
\label{sec:s_tumour}

\noindent The change maps of main-paper Figs.~1 and 8 show how much each local pathology feature is forecast to change.
This section backs the tumor result of Sec.~4.2 of the main paper and asks how much tumor signal the forecast features still carry.
The serial sections carry no tumor outlines, so the labels come from a linear tumor probe on H-optimus-1~\cite{scalbert2026hoptimus1} tokens (details below).
A linear probe on CONCH~\cite{lu2024conch} tokens then predicts, for each token of the forecast, whether the adjacent section holds tumor there.
Reading tumor signal from the features is not the same as localizing lesions reliably, which remains to be validated (main-paper Sec.~5).
Where tumor disappears, \ours gains $+1.59$ AUROC points over copy and $+0.99$ over Gaussian-smoothed copy.
Where tumor appears, Gaussian-smoothed copy already accounts for 0.52 of the 0.54-point gain over copy, so \ours is only 0.02 points above it ($96.86$ vs.\ $96.84$, \cref{tab:s_tumour}) and we report the two as on par.
A pathologist blind to the labels confirmed them in 34 of 40 pairs (below).

\input{tables/s5_tumour}
\input{tables/s9_patient}
\input{tables/s15_ci_lowdata_compact}

The H-optimus-1~\cite{scalbert2026hoptimus1} probe is trained on the 136 training slides of the 196 COBRA~\cite{cobra,cobradata} resections that carry tumor annotations. Its decision threshold is chosen on the 20 validation slides, and the patch AUROC of $0.995$ is measured on the remaining 40 test slides.
These training slides do not overlap the skin test slides.
A second linear probe, trained the same way on CONCH~\cite{lu2024conch} tokens (AUROC 0.994), reads every forecast, so the labels come from an encoder that no forecaster sees.
The true adjacent-section tokens are therefore not an upper bound: they are read by the CONCH~\cite{lu2024conch} probe, not by the labeling probe, and a forecast can match the labels slightly better.

\Cref{tab:s_tumour} shows that \ours achieves the highest point estimate among these forecasts in every AUROC column, with a negligible 0.02-point margin over smoothed copy where tumor appears.
Where tumor disappears, its gain of $+0.99$ over Gaussian-smoothed copy has a 95\% patient-bootstrap CI of $[0.30, 1.63]$ (each test pair forecast from the unwarped section).
\ours also achieves the lowest Brier score among the evaluated forecasts, indicating better overall probabilistic prediction quality. The AUROC gains over copy are small on all tokens and larger where tumor appears or disappears, where the adjacent section differs from copy.

These AUROCs pool tokens from all tiles, so a forecast could gain by raising the tumor probability of whole tiles.
We therefore also test whether, inside a tile, the forecast features still separate the new-tumor tokens from the tumor-free ones.
In the 197 test forecasts (scored across both directions of the 4{,}000 test pairs, 8{,}000 directed forecasts) whose tile holds at least 10 tokens of new tumor and 40 tokens without tumor in either section, from 67 slides, we compute per tile the AUROC of the new-tumor tokens against the tumor-free ones.
Averaged per slide, the AUROC of \ours beats that of copy on 54 of the 67 slides, with a median gain of 0.031.

\paragraph{Pathologist reading.}
One pathologist read 40 test pairs from 40 slides, 20 sampled where the automatic labels mark at least 10 tokens of new tumor and 20 at random, without knowing the group.
Each pair showed the two H\&E fields (0.25\,mm, the input of the model) and two maps of predicted change, \ours and ridge in random order with their top-20 tokens outlined, with four questions: whether the outlined region changes in $z{+}1$ (Q1), the type of change (Q2), diagnostic relevance from 1 to 5 (Q3), and which map helps more (Q4).
Q2 separates the groups: tumor edge or shape changes in 15/20 label-positive against 1/20 random pairs, and no tumor in either section in 5/20 against 19/20. Agreement with the labels is 34/40 (Wilson 95\% CI 0.71--0.93).
Q1 was ``partly'' for both maps on all 40 pairs, Q3 was 1 on 39 and Q4 ``neither'' on all, so the pre-registered comparison of the two maps, the share of \ours outlines confirmed, is 40/40 for both and does not separate them: at this field size and without the slide, the reader could not grade where the change matters.

\section{Second reading by the same pathologist}
\label{sec:s_reader2}

\noindent This section reports the second reading behind the outline comparison of Sec.~4.2 of the main paper.
The pathologist of \cref{sec:s_tumour} later completed a blinded study whose sampling, tasks and decision rules were registered before any answer was seen, and we report it separately from the first reading.
In the test set, the true change of 4{,}142 of the 8{,}000 directed pairs (51.8\%) is dominated by a difference in focus: inside the 20 tokens that change most, the variance of the Laplacian of one section is at least twice that of the other.
The study therefore sampled 48 pairs, one per patient, below this threshold and with a mean token change above the test-set median.
Each pair appeared twice: first the true $z{+}1$ beside the section generated by the fine-tuned CEKWorld 3D in random order, asking which one is real, and then $z$ and the true $z{+}1$ with the top-20 tokens of \ours and of the fine-tuned CEKWorld 3D outlined in random order, asking which outline better marks where the tissue changes (A, B, about the same, neither).
Six attention checks outlined the 20 tokens that truly change most against the 20 that change least, and six pairs were repeated with the sides swapped.
The reader picked the real section in 46 of 48 pairs (Clopper--Pearson 95\% CI 0.86--0.99), so at this field size the generated sections are distinguishable from real ones.
All six attention checks were passed.
In the localization task, 40 of 48 answers were ``about the same'', and the other 8 all chose \ours (95\% CI 0.63--1.00, exact two-sided $p=0.008$). This meets the registered criterion, but on 8 pairs.
Four of the six repeated pairs got the same answer, and the other two changed from ``about the same'' to \ours.
In the second half of the study, 22 of 23 localization answers were ``about the same'', five of them in a row under 4\,s each.
The registered agreement between two readers (Cohen's $\kappa$) does not apply, because both readings come from one pathologist.
The reader commented: ``Real or generated? was quite interesting, but Where did it change? is not something the human eye can assess. I answered almost at random'' (translated).
We therefore do not take the localization result as evidence that a pathologist can tell from a change map where the tissue changes.

\section{Confidence intervals for key comparisons}
\label{sec:s_ci}

\noindent This section collects the confidence intervals behind the comparisons named in the main paper.
Unless otherwise stated, intervals are 95\% bootstrap confidence intervals from 1{,}000 resamples. Comparisons use paired resamples: slides for skin test and validation pairs, patients for the tumor analyses, tissue columns for a single 3D test biopsy, and biopsies for the six-fold held-out prostate analysis. A paired interval including zero does not establish equivalence, so we report it as no statistically significant difference. Where paired intervals are unavailable, we do not claim paired-bootstrap significance. \Cref{tab:s_ci_main,tab:s_ci_lowdata} give the principal full-data and low-data comparisons, \cref{tab:s_resolution_ci_key,tab:s_sampling_ci_key,tab:s_registration_ci_key,tab:s_tumour_ci_key,tab:s_depth_ci_key,tab:s_energy_ci_key} those for the resolution, sampling, registration, tumor-signal, depth-interval and energy comparisons, and selected secondary intervals appear alongside the corresponding experiments.

\input{tables/s14_ci_main_compact}
\input{tables/s_resolution_ci_key}
\input{tables/s_sampling_ci_key}
\input{tables/s_registration_ci_key}
\input{tables/s_tumour_ci_key}
\input{tables/s_depth_ci_key}
\input{tables/s_energy_ci_key}

Slides from the same patient may be correlated. \Cref{tab:s_patient} repeats the bootstrap with the 107 test patients as resampling units (carried out on the pre-rescoring both-direction batch of 8{,}000 directed forecasts as a slide-vs.-patient sensitivity check). Of these, 87 contribute only one slide, and no confidence bound shifts by more than 0.002. Of the 375 slide-bootstrap comparisons whose intervals exclude zero, 374 remain so under patient resampling, and the sole exception does not support a main-paper claim.

\makeatletter\setlength{\@fptop}{0pt}\setlength{\@fpsep}{8pt}\setlength{\@fpbot}{0pt plus 1fil}\makeatother

\clearpage
{
    \small
    \bibliographystyle{ieeenat_fullname}
    \bibliography{main}
}
\end{document}

%% file: preamble.tex
\usepackage{cuted}

\usepackage{currfile}

\usepackage{caption}

\usepackage{xspace}

\newcommand{\ours}{\oursname\xspace}
\AtBeginDocument{\pdfstringdefDisableCommands{\let\ours\oursname}}
\usepackage{amsmath,amssymb}
\usepackage{booktabs,multirow,pifont}
\usepackage[table]{xcolor}
\definecolor{first}{HTML}{96B7F0}
\definecolor{second}{HTML}{BCD1F5}
\definecolor{third}{HTML}{D9E5F9}
\definecolor{hero}{HTML}{2D6FE0}
\definecolor{peer}{HTML}{E07A2D}
\newcommand{\cmark}{\textcolor[HTML]{2E7D32}{\ding{51}}}
\newcommand{\xmark}{\textcolor[HTML]{C62828}{\ding{55}}}

%% file: fig/teaser.tex
\maketitle

%% file: sec/0_abstract.tex
\begin{abstract}
Pathologists cut serial sections for extra stains and deeper levels, yet each costly section stays unknown until it is cut and stained.
A world model that forecasts, from the current section, how the next one changes could preview it before cutting.
However, registered serial sections are scarce, which limits the training of such a model.
Directly training an image generator on these few pairs raises two problems: (a) Adjacent sections share most of their structure, so a forecast that predicts no change still scores high on image similarity.
(b) Designed for realism, the generators we test predict changes that are too large and off the true direction.
Their unscaled single samples thus lie farther from the true section in feature space than the current section does.
To address these problems, we propose \ours, a world model that forecasts the change between sections in frozen pathology features.
To make up for the scarce pairs, \ours is first pretrained on 3D prostate volumes and then fine-tuned on the target dataset.
For (a), we score each forecast by how much of the error of reusing the current section it removes.
For (b), \ours keeps the tokens of the current section and adds a learned change to each, initialized at zero.
Trained on only 1\% of the skin training patients (four patients per draw), \ours has the lowest average error among the forecasters we trained on the same data.
On held-out prostate biopsy volumes, it also beats reusing the current section at deeper intervals of 100--300\,\textmu m.
Our code will be made publicly available.
\vspace{-2em}
\end{abstract}

%% file: sec/1_intro.tex
\section{Introduction}
\label{sec:intro}
\input{fig/fig1_float}

World models learn to simulate how a physical system evolves~\cite{ding2025survey,ha2018worldmodels,lecun2022path,zhou2025dinowm,baldassarre2025dinoworld,assran2025vjepa2}, which makes them a natural fit for serial histology, where tissue changes from one section to the next. As shown in \cref{fig:teaser}, such a model can infer from the current section where and how the next section will change, which brings two benefits: \textbf{1)}\textit{~Preview before cutting.} Pathologists cut additional sections from the same block for extra stains~\cite{dehaan2021special} and molecular assays~\cite{cho2026spatial}, and they cut deeper levels when a section is insufficient for diagnosis~\cite{mudaliar2016changing}. Because each of these sections stays unknown until it is cut and stained, a forecast lets pathologists see the likely change in the next section before they cut it. \textbf{2)}\textit{~Locate the change.} The predicted change can be drawn as a change map, which shows the regions where the tissue changes most. These benefits lead to a question: \textit{``Can we build a world model of serial sections that is trained on data from only a few patients and forecasts, from the current section, how the next one changes?''}

However, training such a world model is challenging, because registered histology sections are hard to obtain: public registration benchmarks are small~\cite{borovec2020anhir,lotz2023comparison}, our skin data~\cite{cobra,cobradata} do not record the spacing between sections, and most serial groups hold only two sections. Unlike general domains, where models can be trained on complete paired data~\cite{karypidis2025dinoforesight,kerssies2026deltatok}, a histology world model also faces the high similarity between adjacent sections. Therefore, the acquired series contain very little change, and most regions share highly similar representations (\cref{sec:diagnosis}), which directly keeps the model from learning truly meaningful information about the change.

\begin{figure}[t]
\centering
\includegraphics[width=\linewidth]{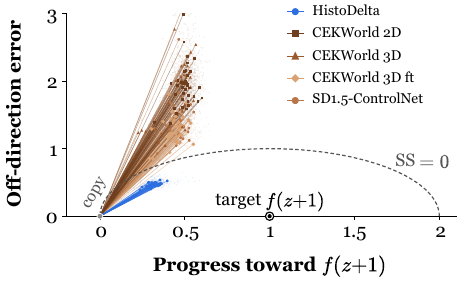}
\vspace{-2em}
\caption{\textbf{The generators change the section too much, and mostly off the direction of the true change.}
Points inside the dashed arc beat copy (\cref{eq:direction}), with one point per validation pair, copy at $(0,0)$, the target at $(1,0)$ and unequal axis scales (ft, fine-tuned on skin).}
\label{fig:archery}
\vspace{-0.6em}
\end{figure}

A practical approach is to train a generative model~\cite{kong2026cekworld,yang2025mewm,wang2026brainwm,rombach2022ldm,zhang2023controlnet} directly on this dataset to capture the small change between sections. However, this strategy is limited in two fundamental ways. (a)~Image similarity hides the change. These models are scored by image similarity metrics such as PSNR, SSIM and LPIPS, while adjacent sections share most of their structure, so the scores are set mainly by the shared structure. Reusing the current section, which we call \emph{copy}, therefore scores high without predicting any change, and on our pairs it even outscores every generator we test on all three metrics (\cref{tab:imgsim_direction}). (b)~The generators inflate the change. Although their outputs look like H\&E sections, the changes they predict are too large and mostly off the true direction (\cref{fig:teaser}b and \cref{fig:archery}). With unscaled single samples, the generators we test all have a higher error than copy in a frozen pathology feature space. Serial sections themselves follow two particular regularities. Within each pair, adjacent sections are mostly the same, so a forecast needs to learn only the change. Guided by this regularity, a forecast should also be scored by how much it improves on copy rather than by how similar it looks. Beyond the pairs, 3D tissue volumes are imaged at known depth intervals~\cite{xie2022otls,xie2023pcadata,song2024tripath}, which supply many tissue pairs of known spacing and fill in what the real section data lack.

Based on these two regularities, we propose \ours, which forecasts the change between sections in a frozen pathology feature space (CONCH~\cite{lu2024conch}) instead of generating images, just as video forecasting uses frozen visual features~\cite{karypidis2025dinoforesight}. \ours has two designs:

\textbf{Copy-anchored residual} guides the world model to start from the features of the current section. First, CONCH~\cite{lu2024conch} extracts the current feature tokens as the copy starting point, and a transformer~\cite{vaswani2017attention} uses these tokens and the depth interval (a single learned embedding when the spacing is unrecorded) to predict a dense change for each token. The output layer is zero-initialized, so training starts exactly at copy and learns only the change. Anchoring the forecast at copy also keeps its predicted change small, unlike the generators.

\textbf{Skill-score evaluation and 3D tissue pretraining.} We score each forecast with the skill score~\cite{murphy1988skill}, which is the fraction of the error of copy that the forecast removes: copy scores 0, a positive score means the forecast beats copy, and a negative score means it is worse than directly reusing the current section; this score comes from the persistence reference in weather forecasting~\cite{murphy1988skill,rasp2020weatherbench}. We use it to judge whether the change predicted by the model is better than reusing the current section. In addition, \ours is pretrained on 3D tissue data~\cite{xie2022otls,xie2023pcadata,song2024tripath} to make up for the scarce pairs and is then fine-tuned on the target dataset; on CONCH~\cite{lu2024conch}, what transfers is mainly a tissue representation, and the correct depth order adds only a little more (\cref{sec:lowdata}).

Our contributions are as follows:
\begin{itemize}
  \item We propose \ours, a world model of serial sections that predicts a dense residual feature change on top of copy. Unlike DeltaTok~\cite{kerssies2026deltatok}, it predicts a residual for every token instead of compressing the change into one delta token. It learns from few real serial sections of unknown spacing by transferring from prostate volumes to skin.
  \item We show that the image generators we test, scored by unscaled single samples, lose to copy because they inflate the change and point it off the true direction. We instead score forecasts against copy with the skill score.
  \item With only 1\% or 2\% of the training patients, \ours has the lowest average error among the forecasters we trained on the same data. On held-out prostate volumes, it also beats copy at 100--300\,\textmu m, the spacing range of clinical deeper levels.
\end{itemize}

\begin{figure*}[t]
\centering
\includegraphics[width=\textwidth]{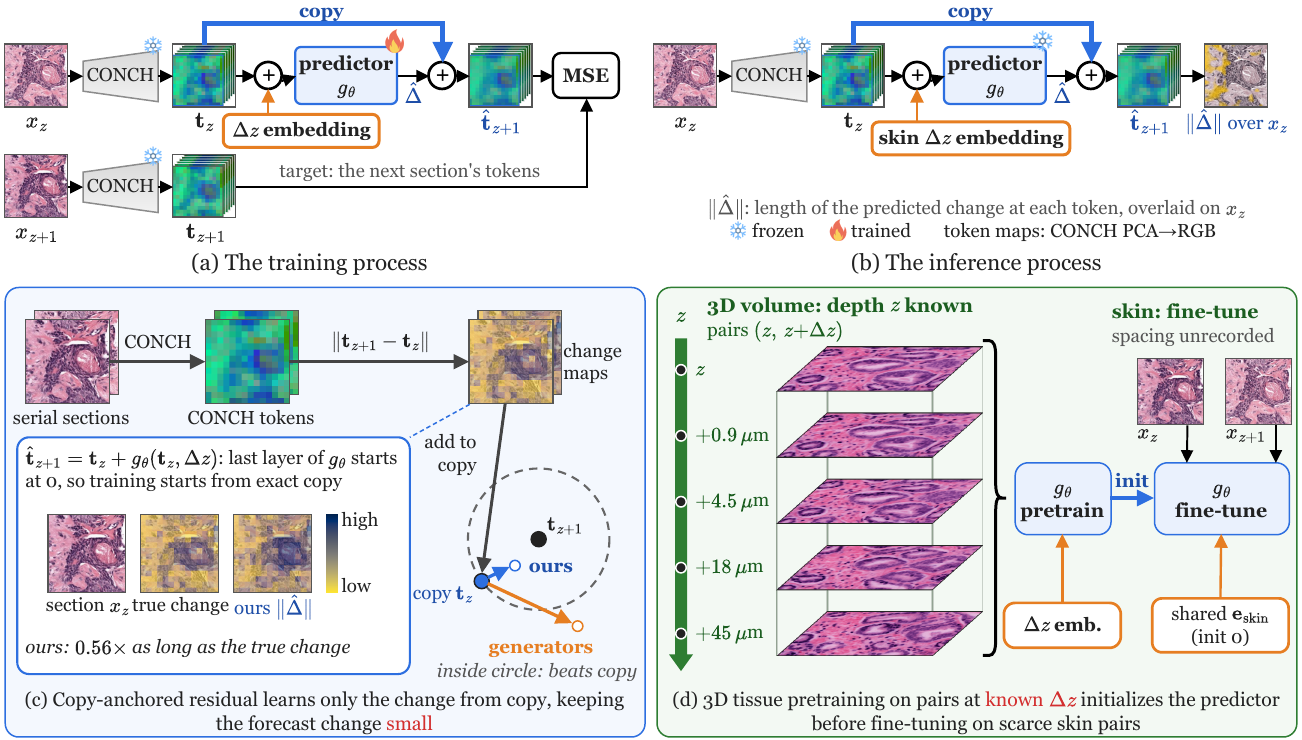}
\vspace{-0.9em}
\caption{\textbf{\ours forecasts CONCH~\cite{lu2024conch} tokens with a copy-anchored residual.}
(a) Training and (b) inference: $g_\theta$ adds a predicted change $\hat{\Delta}$ to the copy $\mathbf{t}_z$, and no image is generated; (c) the zero-initialized residual starts training from exact copy, keeping the forecast change small, and (d) 3D tissue pretraining at known $\Delta z$ mainly transfers a tissue representation and initializes the skin predictor.}
\label{fig:method}
\vspace{-0.7em}
\end{figure*}

%% file: fig/fig1_float.tex
\begin{figure}[t]
\centering
\includegraphics[width=\columnwidth]{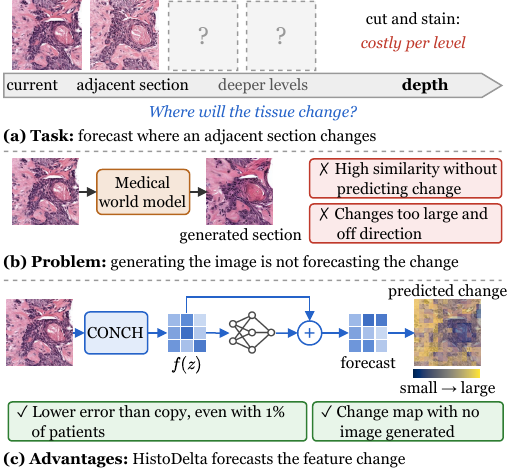}
\vspace{-1.6em}
\caption{\textbf{(a) Task:} forecast where the tissue will change in a section that is not yet cut. \textbf{(b) Problem:} medical world models generate a section whose changes are too large and off direction. \textbf{(c) Advantages:} \ours adds a learned change to the CONCH features of section $z$, and its forecasts beat copy even with 1\% of the patients and give a change map without generating an image.}
\label{fig:teaser}
\end{figure}

%% file: sec/2_related.tex
\section{Related Work}
\label{sec:related}

\paragraph{Serial histology and 3D tissue.}
A few 2D sections can misrepresent 3D tissue structure, so serial sections and 3D imaging are used to recover it~\cite{xie2022otls}.
Existing methods fall into two groups: \textit{reconstruction} methods register a full stack of cut sections into a 3D volume~\cite{roberts2012registration,kiemen2022coda} or image intact tissue with light-sheet microscopy~\cite{glaser2017otls,xie2022otls}, and \textit{interpolation} methods synthesize an intermediate section from its two neighbors, as InterpolAI~\cite{joshi2025interpolai} does for histology images and Spaceland~\cite{xu2026spaceland} does for pathology features.
However, both groups need tissue on both sides of the target, either cut or imaged.
PathoS2VD~\cite{wang2026pathos2vd} generates pseudo z-stacks across focal planes, not physically cut deeper sections.
None of these methods forecasts a section that is not yet cut.

\paragraph{World models.}
Existing world models fall into two groups by what they predict.
Generative world models predict future images, as in medicine for contrast-enhancement kinetics (CEKWorld~\cite{kong2026cekworld}), tumor treatment response (MeWM~\cite{yang2025mewm}), and glioblastoma progression (Brain-WM~\cite{wang2026brainwm}).
These models often build on latent diffusion~\cite{rombach2022ldm} and ControlNet~\cite{zhang2023controlnet}, aim for realistic images, and are scored by image similarity.
Feature-space world models instead predict frozen representations, in video forecasting~\cite{luc2017predicting,karypidis2025dinoforesight,baldassarre2025dinoworld} and planning~\cite{zhou2025dinowm,assran2025vjepa2}.
They are designed for abundant video, and DeltaTok~\cite{kerssies2026deltatok}, for example, trains on about 4M video samples.
DeltaTok~\cite{kerssies2026deltatok} compresses the feature change between frames into one delta token, and its Appendix~C pairs this token with a deterministic DINO-Foresight~\cite{karypidis2025dinoforesight} forecaster, the setting closest to ours.
In medical imaging, P$^3$~\cite{gu2026p3} forecasts future breast MRI scans in a feature space.
SliceWorld~\cite{tian2026sliceworld} pools DINOv2~\cite{oquab2024dinov2} patch tokens into one vector per CT slice and regresses the vectors of the next five slices for CT report generation, and it pretrains on thousands of patients.
Pathology foundation models such as CONCH~\cite{lu2024conch} and UNI~\cite{chen2024uni} provide frozen representations for tissue.
Unlike DeltaTok~\cite{kerssies2026deltatok} and SliceWorld~\cite{tian2026sliceworld}, we predict a dense change at every CONCH~\cite{lu2024conch} token from few serial histology pairs.

\paragraph{Copy baselines.}
We use copy, called persistence in weather forecasting, as our skill-score reference~\cite{murphy1988skill,rasp2020weatherbench}; it is also a baseline in video prediction~\cite{lotter2017prednet} and medical imaging~\cite{disch2025tfm,joshi2026dtcs,liu2026tracer,tian2026sliceworld}.

%% file: sec/3_diagnosis.tex
\section{Methodology}
\label{sec:method}
As shown in \cref{fig:method}, \ours realizes a world model of serial sections (formulated in \cref{sec:formulation}) by predicting a dense change for each frozen CONCH~\cite{lu2024conch} token according to the depth interval and adding it back to copy, so that the predicted change is not inflated as in the generators (copy-anchored residual, \cref{sec:serialworld}), by scoring each forecast against copy with the skill score (\cref{sec:diagnosis}), and by pretraining on 3D tissue volumes before fine-tuning on the target dataset to make up for the scarce pairs (\cref{sec:pretrain}).

\subsection{Problem Formulation}
\label{sec:formulation}

As shown in \cref{fig:method}(a), during training, given the current section $x_z$ and a depth interval $\Delta z$, CONCH~\cite{lu2024conch} encodes $x_z$ into the tokens $\mathbf{t}_z=f(x_z)$, which the predictor $g_\theta$ then reads together with a $\Delta z$ embedding to predict a change $\hat{\Delta}$ that is added back to $\mathbf{t}_z$ to give the forecast
\begin{equation}
\hat{\mathbf{t}}_{z+1}
=
M_\theta(\mathbf{t}_z,\Delta z)
=
\mathbf{t}_z+g_\theta(\mathbf{t}_z,\Delta z).
\label{eq:serialworld}
\end{equation}
The target is the CONCH~\cite{lu2024conch} tokens $\mathbf{t}_{z+1}$ of the next section, and the model is trained with the mean squared error, so it learns the change between sections. Training has two steps: \ours is first pretrained on 3D volumes (\cref{sec:pretrain}) and then fine-tuned on the target dataset. As shown in \cref{fig:method}(b), the predictor is frozen at inference, and skin pairs use one shared $\Delta z$ embedding; overlaying $\|\hat{\Delta}\|$ on $x_z$ then gives the change map.

\subsection{Scoring Forecasts Against Copy}
\label{sec:diagnosis}

Adjacent sections are highly similar, so copy is a strong reference: its squared token error is less than one-third of that of a section from another slide (the input-agnostic null predictor in \cref{sec:setup,tab:main}, listed as ``Section from another slide'' in \cref{tab:imgsim_direction}). Registering the current section onto the next one barely changes copy's score, so misalignment is not its main error source (supplementary Sec.~\ref{sec:s_warp}). We therefore score forecasts with the skill score in the token space of CONCH~\cite{lu2024conch}, so that image generators and feature forecasters share one scale. Each $256{\times}256$-pixel H\&E patch is encoded into a $14{\times}14$ grid of CONCH~\cite{lu2024conch} tokens (supplementary Sec.~\ref{sec:s_data}), and for a forecast $\hat{\mathbf{t}}_{z+1}$, the skill score~\cite{murphy1988skill} relative to copy is
\begin{equation}
\mathrm{SS}=1-
\frac{\sum_{s=1}^{S}\mathrm{MSE}_s(\hat{\mathbf{t}}_{z+1})}
{\sum_{s=1}^{S}\mathrm{MSE}_s(\mathbf{t}_z)},
\label{eq:ss}
\end{equation}
where $\mathrm{MSE}_s(\mathbf{u})$ is the mean squared Euclidean error between $\mathbf{u}$ and the true tokens $\mathbf{t}_{z+1}$ over the tokens and pairs of slide $s$. SS is thus the fraction of copy's squared error that the forecast removes, and positive values beat copy. An image generator enters through its encoded output $f(\hat{x}_{z+1})$.

\input{tables/t_imgsim_direction}

\input{tables/t3_main}
Image generators aim for realistic adjacent sections, so we ask whether they forecast better than copy. We evaluate SD1.5-ControlNet~\cite{rombach2022ldm,zhang2023controlnet} and the medical world model CEKWorld~\cite{kong2026cekworld} in its 2D and 3D variants, together with CEKWorld 3D fine-tuned on our skin data, and all four settings follow their published configurations without extensive tuning (supplementary Sec.~\ref{sec:s_peers}).

\vspace{-1em}
\paragraph{Generative forecasts fall below copy.}
Scored by one unscaled sample, all four settings fall below copy in CONCH~\cite{lu2024conch} token error, with SS from $-0.95$ to $-2.63$ (\cref{tab:main}). Their outputs look like H\&E sections (\cref{fig:teaser}), yet they lie farther from the true section than copy. In a blinded reading, a pathologist told the real section from the fine-tuned CEKWorld 3D~\cite{kong2026cekworld} output in 46 of 48 pairs. This verdict holds for single unscaled samples scored by token error, while some settings beat copy when eight images are averaged in pixels, when the change is rescaled, or under the energy score (supplementary Secs.~\ref{sec:s_peers} and \ref{sec:s_energy}). The token mean of eight samples and its extrapolation to infinitely many samples stay below copy (supplementary Tab.~\ref{tab:s_ensemble}).

\vspace{-1em}
\paragraph{The generators inflate the change off its direction.}
To locate the error, we compare the predicted change with the true change (\cref{fig:archery}). Let
$\mathbf{d}=\mathbf{t}_{z+1}-\mathbf{t}_z$
and
$\mathbf{e}=\hat{\mathbf{t}}_{z+1}-\mathbf{t}_z$,
flattened across all tokens. We split the error into progress toward the target $x$ and off-direction error $y$:
\begin{equation}
x=\frac{\langle\mathbf{e},\mathbf{d}\rangle}
{\|\mathbf{d}\|^2},
\qquad
y=\frac{\|\mathbf{e}-x\mathbf{d}\|}
{\|\mathbf{d}\|}.
\label{eq:direction}
\end{equation}
A forecast lies closer to the true section than copy exactly when $(1-x)^2+y^2<1$, the dashed arc in \cref{fig:archery}, and a value $y>1$ means a predicted change longer than the true one. The generators make more progress than \ours, with a median $x$ of $0.44$--$0.50$ against $0.31$, but their median off-direction error is far larger, $y=1.27$--$1.89$ against $0.46$. Only 2 of the generators' 4{,}000 pairs lie inside the arc, against 999 of the 1{,}000 pairs of \ours. Their predicted changes are thus inflated and off the true direction, which motivates learning a small change anchored at copy (\cref{sec:serialworld}).

\subsection{Copy-Anchored Residual Forecasting}
\label{sec:serialworld}
As shown in \cref{fig:method}(c), since copy is a strong reference and the generators inflate the change, \ours anchors the forecast at copy and predicts only the change, which keeps the predicted change small, unlike the inflated changes of the generators. Its forecasts are also close to the true direction, as are those of the direct transformer trained in the same feature space (median off-direction error 0.46 and 0.52, against 1.27--1.89 for the generators; \cref{fig:archery}).

\vspace{-1em}
\paragraph{Frozen token forecasting}
\label{sec:token}
predicts this residual change on the $14{\times}14$ CONCH~\cite{lu2024conch} token grid, with 768 channels per token, and is trained with the mean squared error to the true adjacent-section tokens while the encoder stays frozen. Because no image is generated, \ours has no VAE reconstruction error (supplementary Fig.~\ref{fig:s_vae}). Squared-error training targets the conditional mean, which averages over plausible changes and shrinks each one. Consistent with this, the predicted changes of \ours are on average 0.56 times as long as the true ones.

\vspace{-1em}
\paragraph{Zero-initialized residual}
\label{sec:copystart}
adds a predicted change to copy instead of predicting the adjacent section from scratch (\cref{eq:serialworld}), where $g_\theta$ is a six-layer transformer of width 512 that reads the frozen tokens and a $\Delta z$ embedding (\cref{fig:method}). Its output layer is zero-initialized before 3D pretraining, so \ours starts as exact copy, whereas DeltaTok~\cite{kerssies2026deltatok} initializes small LayerScale values so that its decoder is approximately an identity map. Fine-tuning on skin then starts from the pretrained parameters, not from copy (\cref{sec:pretrain}).

In a scratch-training ablation on 5\% of the training patients (without 3D pretraining), zero initialization speeds up early training, reaching a validation SS of $0.17$ after 500 steps, against $0.02$ without it (validation logged during training on both directions; \cref{fig:ablation}(b) and supplementary Sec.~\ref{sec:s_design}). Later in training, the final scores with and without it differ by at most $0.01$, and with all training patients the direct transformer is slightly better (\cref{tab:main}).

\subsection{3D Tissue Pretraining for Scarce Pairs}
\label{sec:pretrain}
As shown in \cref{fig:method}(d), copy-anchored residual handles the small change, but registered pairs remain scarce. Because 3D tissue volumes supply many section pairs at known depth intervals, \ours is first pretrained on such volumes and then fine-tuned on the scarce skin pairs (\cref{fig:method}(a,b)). What transfers is mainly a tissue representation (\cref{sec:lowdata}).

\vspace{-1em}
\paragraph{3D pretraining} uses 100k plane pairs from four prostate biopsy volumes in PCa Bx 3Dpathology~\cite{xie2022otls,xie2023pcadata}, whose light-sheet imaging provides four known depth intervals from 0.9 to 45\,\textmu m (supplementary Sec.~\ref{sec:s_data}).

\vspace{-1em}
\paragraph{Skin fine-tuning} starts from the pretrained model. Because the skin spacing is unrecorded, all skin pairs share one learned $\Delta z$ embedding, initialized to zero, which acts as a domain offset rather than a physical depth interval.

%% file: tables/t_imgsim_direction.tex
\begin{table}[t]
\centering
\small
\caption{\textbf{Image similarity favors copy, while the generators' changes go off the true direction.} (a) Copy outscores every generator on PSNR, SSIM and LPIPS; (b) the generators' off-direction error $y$ (\cref{eq:direction}) exceeds the true change, while both feature-space forecasters stay close to the true direction even with 1\% of the training patients (1{,}000 validation pairs of \cref{fig:archery}; 1\% rows average four patient draws, the 1\% direct transformer is validation-rescaled, and the best three per scored column (excluding $y$) are marked; CEKWorld 3D is trained on 3D prostate volumes only).}
\label{tab:imgsim_direction}
\footnotesize
\setlength{\tabcolsep}{3.5pt}
\begin{tabular}{lccc}
\toprule
\textit{(a) Image similarity} & PSNR$\uparrow$ & SSIM$\uparrow$ & LPIPS$\downarrow$ \\
\midrule
Copy & \cellcolor{first}\textbf{16.13} & \cellcolor{first}\textbf{0.232} & \cellcolor{first}\textbf{0.264} \\
SD1.5-ControlNet & \cellcolor{third}13.98 & \cellcolor{third}0.128 & \cellcolor{third}0.364 \\
CEKWorld 2D & 8.43 & 0.075 & 0.640 \\
CEKWorld 3D & 8.46 & 0.077 & 0.646 \\
CEKWorld 3D (fine-tuned) & \cellcolor{second}14.48 & \cellcolor{second}0.159 & \cellcolor{second}0.325 \\
Section from another slide & 12.79 & 0.096 & 0.537 \\
\midrule
\textit{(b) Change direction} & \shortstack{Training\\patients} & $y\downarrow$ & \shortstack{Closer than\\copy$\uparrow$} \\
\midrule
SD1.5-ControlNet & All & 1.37 & 1/1{,}000 \\
CEKWorld 2D & All & 1.89 & 0/1{,}000 \\
CEKWorld 3D & 3D only & 1.85 & 0/1{,}000 \\
CEKWorld 3D (fine-tuned) & All & 1.27 & 1/1{,}000 \\
\midrule
\ours & All & 0.46 & \cellcolor{first}\textbf{999/1{,}000} \\
\ours & 1\% & 0.47 & \cellcolor{third}997/1{,}000\,\footnotesize{(995--998)} \\
Direct transformer & All & 0.52 & \cellcolor{second}998/1{,}000 \\
Direct transformer & 1\% & 0.41 & 988/1{,}000\,\footnotesize{(983--997)} \\
\bottomrule
\end{tabular}
\end{table}

%% file: tables/t3_main.tex
\begin{table*}[tp]
\centering
\caption{\textbf{Feature-space forecasters beat copy, and \ours has the lowest error with 1--2\% of the patients.}
SS (\cref{eq:ss}) is $0$ for copy and positive when a forecast beats it, with the best three per column marked, on 1,000 validation pairs (Val) and 4,000 test pairs (1\%, 2\%, Test), each forecast from the unwarped section (\cref{sec:setup}).}
\label{tab:main}
\small
\setlength{\tabcolsep}{2.5pt}
\begin{tabular}{ll ccc cccc}
\toprule
& & \multicolumn{3}{c}{Properties} & \multicolumn{4}{c}{Skill vs copy (SS) $\uparrow$} \\
\cmidrule(lr){3-5}\cmidrule(lr){6-9}
Type & Method & \shortstack{No pixel\\decoder} & \shortstack{Residual\\on copy} & \shortstack{3D\\pretrained} & 1\% & 2\% & Val (100\%) & Test (100\%) \\
\midrule
\multirow{2}{*}{Reference}
 & Copy                        & \cmark & --     & --     & $0$ & $0$ & $0$ & $0$ \\
 & Null (input-agnostic)       & --     & --     & --     & -- & -- & $-2.49$ & $-2.44$ \\
\midrule
\multirow{4}{*}{\shortstack[l]{Pixel\\generation}}
 & SD1.5-ControlNet~\cite{rombach2022ldm,zhang2023controlnet} & \xmark & \xmark & \xmark & -- & -- & $-1.22$ & -- \\
 & CEKWorld 2D~\cite{kong2026cekworld} & \xmark & \xmark & \xmark & -- & -- & $-2.63$ & -- \\
 & CEKWorld 3D~\cite{kong2026cekworld} & \xmark & \xmark & \cmark & -- & -- & $-2.46$ & -- \\
 & \quad fine-tuned on skin & \xmark & \xmark & \cmark & -- & -- & $-0.95$ & $-0.92$ \\
\midrule
\multirow{4}{*}{\shortstack[l]{Feature\\space}}
 & Ridge ($3{\times}3$ tokens)   & \cmark & \cmark & \xmark & $0.192$ & $0.202$ & $0.219$ & $0.216$ \\
 & DINO-Foresight~\cite{karypidis2025dinoforesight} (CONCH port) & \cmark & \xmark & \xmark & \cellcolor{second}$0.224$\textsuperscript{$\dagger$} & \cellcolor{second}$0.238$\textsuperscript{$\dagger$} & $0.304$ & $0.299$ \\
 & Direct transformer            & \cmark & \xmark & \xmark & \cellcolor{third}$0.221$\textsuperscript{$\dagger$} & \cellcolor{third}$0.234$\textsuperscript{$\dagger$} & \cellcolor{first}$0.326$ & \cellcolor{first}$0.319$ \\
 & \quad + 3D pretraining        & \cmark & \xmark & \cmark & $0.218$\textsuperscript{$\dagger$} & $0.232$\textsuperscript{$\dagger$} & -- & -- \\
\midrule
\multirow{2}{*}{Ours}
 & \textbf{\ours}                       & \cmark & \cmark & \cmark & \cellcolor{first}$0.228$ & \cellcolor{first}$0.243$ & \cellcolor{third}$0.310$ & \cellcolor{second}$0.305$ \\
 & \quad w/o 3D pretraining                   & \cmark & \cmark & \xmark & $0.140$\textsuperscript{$\dagger$} & $0.170$\textsuperscript{$\dagger$} &\cellcolor{second}$0.310$ & \cellcolor{third}$0.304$ \\
\bottomrule
\end{tabular}
\\[2pt]
{\scriptsize $^\dagger$ Validation-rescaled results: $\mathbf{t}_z+\alpha(\hat{\mathbf{t}}_{z+1}-\mathbf{t}_z)$, with $\alpha$ fitted in closed form on validation pairs (range: 0.55--0.85). Unscaled 1\% and 2\% scores are 0.089/0.139 for the direct transformer, 0.122/0.165 with 3D pretraining, 0.096/0.148 for DINO-Foresight~\cite{karypidis2025dinoforesight}, and 0.128/0.159 for \ours without 3D pretraining. In Val (100\%), \ours (0.3100) and w/o 3D pretraining (0.3102) tie at three decimal places; shading reflects unrounded values.}
\vspace{-0.6em}
\end{table*}

%% file: sec/4_method.tex
\section{Experiments and Results}
\label{sec:experiments}
\subsection{Comparison Study}
\label{sec:comparison}

\subsubsection{Experimental Protocol}
\label{sec:setup}
\textbf{Datasets.} We evaluate \ours on two datasets: registered serial H\&E sections of skin basal-cell carcinoma from COBRA~\cite{cobra,cobradata}, and held-out 3D prostate biopsies~\cite{xie2022otls,xie2023pcadata,song2024tripath} for known, larger depth intervals (\cref{sec:depth}). Patients are split into disjoint training, validation and test sets. The training set holds 129,408 patch pairs from 365 patients. Most serial groups among the registered pairs we use hold only two sections (supplementary Sec.~\ref{sec:s_data}). We evaluate on fixed subsets of 1,000 validation pairs from 64 slides and 4,000 test pairs from 139 slides. Unless noted otherwise in the supplementary material, each skin pair is scored once, forecasting the warped section from the fixed one (supplementary Sec.~\ref{sec:s_data}). For low-data experiments, we sample 1\% and 2\% of the training patients, which hold four and seven patients. Each fraction has four independent patient draws. Checkpoint selection and validation rescaling still use the full validation split.

\textbf{Baselines.} We compare against persistence (\emph{copy}), an input-agnostic null predictor, and three feature-space baselines, which we port or train ourselves on the same data. Ridge regression predicts the section-to-section change from a $3{\times}3$ neighborhood of CONCH~\cite{lu2024conch} tokens. Each token is first projected onto 256 principal components, and the L2 penalty is selected on validation data. DINO-Foresight~\cite{karypidis2025dinoforesight} is reimplemented to forecast CONCH~\cite{lu2024conch} tokens. A \emph{direct transformer} shares the predictor backbone of \ours but predicts the adjacent-section tokens directly, without the residual connection. The image generators SD1.5-ControlNet~\cite{rombach2022ldm,zhang2023controlnet} and CEKWorld~\cite{kong2026cekworld} are described in \cref{sec:diagnosis} and supplementary Sec.~\ref{sec:s_peers}. \ours has 19.8M parameters and forecasts a pair in 0.09\,ms batched from precomputed tokens (plus 1.0\,ms for batched CONCH encoding; 8.1\,ms combined at batch size~1), while the image generators take 139--270\,ms per pair batched (supplementary Tab.~\ref{tab:s_compute}).

\begin{figure}[t]
\centering
\includegraphics[width=\linewidth]{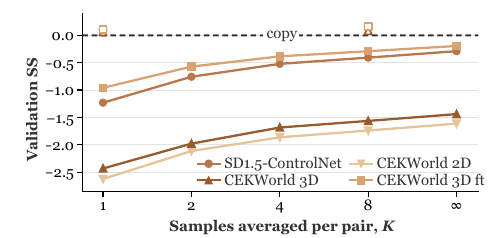}
\vspace{-0.8em}
\caption{\textbf{Averaging more samples raises the generators' skill, but they stay below copy unless rescaled.}
Validation SS of the generators against the number of samples averaged per pair, with rescaled forecasts as hollow markers.}
\label{fig:gen_samples}
\end{figure}

\textbf{Metrics.} We report the slide-aggregated skill score relative to copy (\cref{eq:ss}). Generators are scored on the validation pairs (the skin-fine-tuned CEKWorld 3D~\cite{kong2026cekworld} also on the test pairs), and feature-space methods on both, including the few-patient settings. Where marked, a forecast is rescaled toward copy by a factor fitted on validation data. In low-data comparisons, \ours is unscaled, whereas DINO-Foresight~\cite{karypidis2025dinoforesight} and the direct transformers are rescaled, a setting that favors them. Paired 95\% bootstrap intervals resample slides to account for within-slide correlation (supplementary Sec.~\ref{sec:s_ci}).

\textbf{Implementation.} \ours is pretrained on 3D prostate volumes for 30k steps and fine-tuned on skin sections for up to 30k steps. We use AdamW~\cite{loshchilov2019adamw} with a learning rate of $3\times10^{-4}$. Training uses batch size 256 on a single NVIDIA A100 GPU. Checkpoints are selected by validation performance, and low-data runs also use validation-based early stopping (supplementary Sec.~\ref{sec:s_data}).

\subsubsection{Comparison Analysis}
\label{sec:results}

\begin{figure}[t]
\centering
\includegraphics[width=0.95\linewidth]{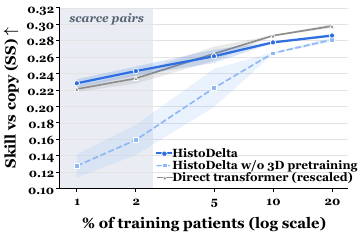}
\vspace{-0.8em}
\caption{\textbf{\ours leads with only 1--2\% of the training patients.}
Test SS on COBRA~\cite{cobra,cobradata} against the training fraction (4 to 73 patients), mean $\pm$ standard deviation over four patient draws, with only the direct transformer validation-rescaled.}
\label{fig:lowdata}
\vspace{-0.6em}
\end{figure}

\textbf{Quantitative Results Analysis.} As shown in \cref{tab:main}, all feature-space forecasters outperform copy on the held-out skin test set. With all training patients, ridge regression reaches $\mathrm{SS}=0.216$, DINO-Foresight~\cite{karypidis2025dinoforesight} $0.299$, \ours $0.305$ and the direct transformer $0.319$. The image generators, in contrast, stay below copy as point forecasts (\cref{sec:diagnosis} and \cref{fig:gen_samples}). With all patients, the direct transformer is thus slightly better than \ours, which scores $0.305$ with and $0.304$ without 3D pretraining. The ranking changes when registered pairs are scarce (\cref{fig:lowdata}).

\textbf{Few Training Patients.} As shown in \cref{fig:lowdata}, \ours performs best when registered training pairs are scarce. Trained on 1\% of the patients, it reaches an unscaled test $\mathrm{SS}$ of $0.228$, the mean over four patient draws, and $0.243$ with 2\%. Ridge regression and the validation-rescaled DINO-Foresight~\cite{karypidis2025dinoforesight} and direct transformers all score lower at both fractions (\cref{tab:main}). Pooled over the four draws, \ours scores higher than rescaled DINO-Foresight by 0.0041 at 1\% (95\% CI 0.0017--0.0064) and 0.0055 at 2\% (0.0036--0.0071). Its margins over the rescaled direct transformer (0.0070 and 0.0089) and the 3D-pretrained direct transformer (0.0097 and 0.0109) also have intervals above 0. Per draw, \ours has a higher point estimate than both direct transformers in all eight draws and than DINO-Foresight in seven; its paired 95\% intervals exclude zero in eight, seven, and seven draws against the 3D-pretrained direct transformer, the direct transformer, and DINO-Foresight, respectively (supplementary Tab.~\ref{tab:s_ci_lowdata}). In the first 1\% draw, the intervals against DINO-Foresight and the rescaled direct transformer include 0.

However, as the number of skin training patients grows, the advantage of \ours narrows. The rescaled direct transformer overtakes it from 5\% of the training patients (\cref{fig:lowdata}). It wins most draws at 5\% and every draw from 10\% on (supplementary Tab.~\ref{tab:s_lowdata}). Thus, the design helps most when registered sections are limited, not at every data scale.

\begin{figure}[t]
\centering
\includegraphics[width=\linewidth]{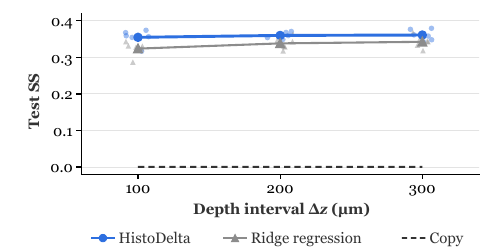}
\vspace{-0.8em}
\caption{\textbf{On held-out prostate biopsies, \ours stays well above copy and, on average, above ridge regression from 100 to 300\,\textmu m.}
Lines are means over six biopsies (points).}
\label{fig:prostate}
\end{figure}

\textbf{Deeper Depth Intervals.}\label{sec:depth} As shown in \cref{fig:prostate}, on six held-out prostate biopsies, \ours beats copy at depth intervals of 100 to 300\,\textmu m. Deeper levels in clinical histology may be 100--300\,\textmu m apart~\cite{elsharouni2022think,vandelft2020bcc}. We therefore add 3D prostate training pairs at these three spacings and train \ours jointly on all seven spacings. Each of the six biopsies is held out in turn, and four of the remaining five volumes train the models and one validates them.

\ours beats copy on all six held-out biopsies at each depth interval, with an average $\mathrm{SS}$ of $0.355$--$0.361$. It also exceeds ridge regression by $0.019$--$0.031$ SS on average across the three intervals. The gain over ridge regression is statistically significant on all six biopsies at 100\,\textmu m, five of six at 200\,\textmu m, and four of six at 300\,\textmu m (with a higher point estimate on five of six at 300\,\textmu m and no significant difference on the remaining biopsies) (supplementary Tab.~\ref{tab:s_sixfold}). These results show forecasting skill at the depth intervals of deeper levels, on held-out prostate light-sheet volumes.

However, ranking and localizing changes become harder at larger depth intervals, although \ours keeps positive forecasting skill. Its across-pair and within-pair correlations fall below those on skin (supplementary Sec.~\ref{sec:s_deeper}). Ridge regression localizes changes better at 200 and 300\,\textmu m (supplementary Tab.~\ref{tab:s_sixfold}).

\subsection{Ablation Study and Model Analysis}
\label{sec:ablation}
\label{sec:lowdata}

\begin{figure}[t]
\centering
\includegraphics[width=\linewidth]{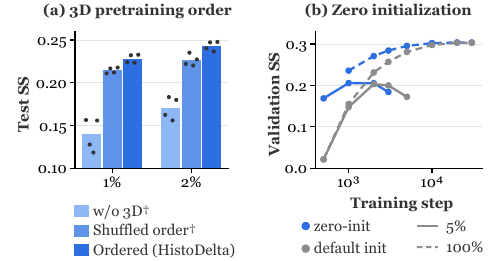}
\vspace{-0.8em}
\caption{\textbf{Depth order in 3D pretraining and a zero-initialized residual both help when patients are few.}
(a) Test SS at 1\% and 2\% of the training patients (bars: mean; points: four patient draws; \dag: rescaled), and (b) validation SS logged during training on both directions, with and without zero initialization.}
\label{fig:ablation}
\end{figure}

\textbf{Component Ablation.} As shown by the ablation rows of \cref{tab:main} (\ours without 3D pretraining, the direct transformer and the direct transformer with 3D pretraining) and by \cref{fig:ablation}(a), both components contribute to the low-data advantage of \ours. Without 3D pretraining, the rescaled residual predictor scores below ridge regression at 1\% and 2\% (\cref{tab:main}). However, 3D pretraining with the target-plane order shuffled keeps most of the gain. Rescaled, it leads \ours without 3D pretraining by 0.065, pooled over the eight low-data draws, against 0.081 for \ours. Correct order still scores 0.015 higher (differences computed before rounding), in all eight draws (supplementary Sec.~\ref{sec:s_lowdata}). Thus, on CONCH~\cite{lu2024conch}, what transfers is mainly a tissue representation, and the correct depth order adds only a little more. In contrast, on UNI2-h~\cite{chen2024uni}, 3D pretraining adds at most 0.003 (test) and nothing on validation.

\textbf{Residual Head and Zero Initialization.} As shown in \cref{fig:ablation}(b), zero initialization of the residual head speeds up early training (\cref{sec:copystart}). Beyond initialization, a direct transformer pretrained on the same 3D volumes also scores below the unscaled \ours at both fractions, even after rescaling. Its fine-tuning resets the output head, whereas \ours keeps the pretrained head (supplementary Tab.~\ref{tab:s_lowdata}). With few pairs, the direct transformer also predicts oversized changes that rescaling must shrink (supplementary Sec.~\ref{sec:s_lowdata}).

\begin{figure*}[t]
\centering
\includegraphics[width=\textwidth]{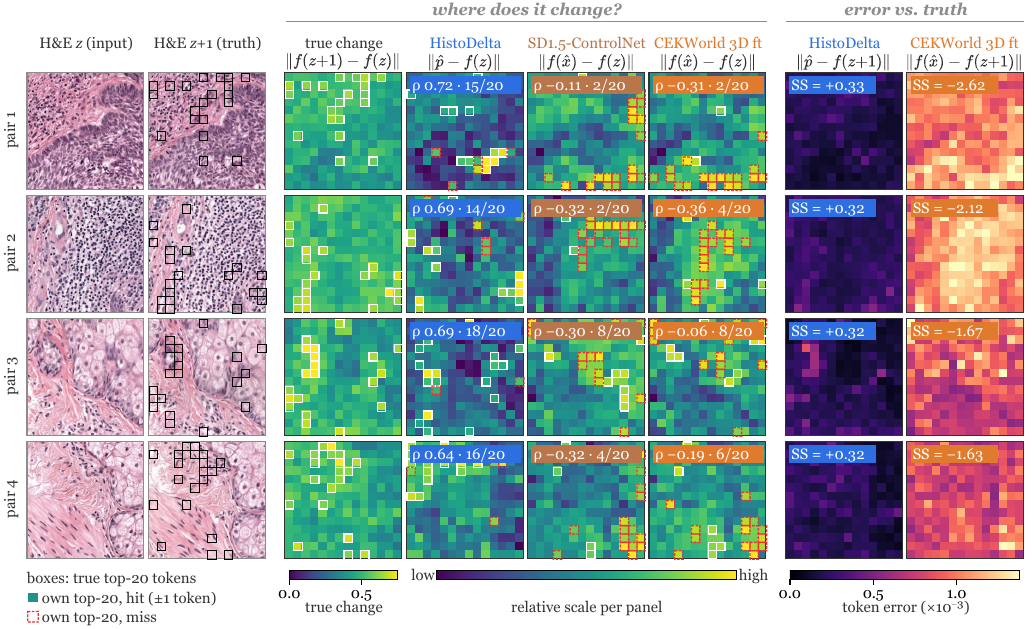}
\vspace{-0.8em}
\caption{\textbf{\ours places its change on the tokens that change in the adjacent section, while both generators spread change over the whole tile.}
Each row is a validation pair (selected from full-tissue pairs to illustrate large differences between \ours and fine-tuned CEKWorld 3D in pairwise SS, change-ranking correlation, and top-20 localization hits; illustrative rather than average performance): H\&E of sections $z$ and $z{+}1$, per-token change for the truth, \ours, SD1.5-ControlNet~\cite{rombach2022ldm,zhang2023controlnet} and the fine-tuned CEKWorld 3D~\cite{kong2026cekworld}, and per-token error with the per-pair skill score for \ours and the fine-tuned CEKWorld 3D.}
\label{fig:qualitative}
\vspace{-1em}
\end{figure*}

\textbf{Encoder.} Beyond CONCH~\cite{lu2024conch}, we also run ridge regression, DINO-Foresight~\cite{karypidis2025dinoforesight} and \ours on UNI2-h~\cite{chen2024uni} features. All six encoder--forecaster combinations beat copy, but the best forecaster depends on the encoder. \ours leads on CONCH~\cite{lu2024conch}, while ridge regression or DINO-Foresight~\cite{karypidis2025dinoforesight} leads on UNI2-h~\cite{chen2024uni} (supplementary Tab.~\ref{tab:principle} and Sec.~\ref{sec:s_resolution}).

\textbf{Change Maps.}\label{sec:spatial} As shown in \cref{fig:qualitative}, feature forecasts show where the tissue changes. In \cref{fig:qualitative}, outlines mark the 20 tokens with the largest true or predicted changes. Each panel uses its own color range, and SS is the pair-level skill score. A hit is a predicted top token within one token of a true top token. In the first two pairs, \ours scores 15 and 14 hits, and the fine-tuned CEKWorld 3D~\cite{kong2026cekworld} 2 and 4 (\cref{fig:qualitative}). The generator spreads its predicted changes, and its errors, more widely across the tissue. With automatic tumor labels, a linear probe on the forecast tokens also flags where tumor appears or disappears in the next section better than copy and ridge regression, and on par with Gaussian-smoothed copy for appearing tumor (supplementary Sec.~\ref{sec:s_tumour}).

Beyond these four pairs, across the 4,000 test pairs, each feature forecaster ranks the true change size at Spearman 0.81--0.83, against 0.75 for ridge regression. The three forecasters are \ours, the direct transformer and DINO-Foresight~\cite{karypidis2025dinoforesight}, and input-only cues score lower (supplementary Tab.~\ref{tab:s_ci_main}). Within each pair, we also rank tissue tokens by the size of their predicted and true changes. The median within-pair Spearman correlations are $0.48$, $0.48$ and $0.47$, against $0.34$ for ridge regression. Each forecaster beats ridge regression at both levels, with paired patient-bootstrap intervals that exclude zero, and the three differ by at most $0.02$. So feature forecasters capture both how much a section changes and where the change lies within it. Asked whether the \ours or the fine-tuned CEKWorld 3D top-20 outline better marks the change, the same pathologist answered ``about the same'' in 40 of 48 pairs and chose \ours in the other 8 (supplementary Sec.~\ref{sec:s_reader2}). However, the pathologist reported difficulty assessing localization at this patch scale, so we do not interpret this reading as evidence of clinical localization accuracy.

%% file: sec/5_Discussion_Limination.tex
\section{Limitations and Future Work}
\label{sec:discussion}
Although \ours has the lowest error with few training patients and beats copy at 100 to 300\,\textmu m, its evaluation is limited to formalin-fixed paraffin-embedded sections~\cite{ozyoruk2022frozen}, skin sections of unknown spacing and six prostate biopsies. Frozen sections and more 3D datasets with recorded spacing are yet to be tested. Moreover, \ours forecasts features rather than images, and only for single patches. Rendering forecasts as images, for which supplementary Sec.~\ref{sec:s_peers} tests a first route through FLUX.1~\cite{bfl2024flux} latents, and extending them to whole slides are the next steps. Token-level localization also remains to be validated: in an earlier blinded reading of 40 pairs comparing \ours and ridge regression in single 0.25\,mm patches ($256{\times}256$ pixels; supplementary Sec.~\ref{sec:s_tumour}), the same pathologist as in \cref{sec:ablation} rated every outlined region of both maps as only partially changed, and in the second reading of \cref{sec:ablation} (48 pairs vs.\ fine-tuned CEKWorld 3D; supplementary Sec.~\ref{sec:s_reader2}) reported difficulty grading localization. A slide-level reader study on whole-slide forecasts would provide this validation. Finally, our skin evaluation scores successfully paired and deformably registered sections (whose patch inclusion uses both tissue masks), rather than unsectioned clinical deployment.

%% file: sec/6_conclusion.tex
\section{Conclusion}
\label{sec:conclusion}

In this paper, we introduced \ours, a world model of serial sections that forecasts how the next section changes from the current one, for costly sections that stay unknown until they are cut and stained. Exploiting the small change between adjacent sections, we devised a forecaster in frozen pathology features under scarce registered pairs, which includes a copy-anchored residual and 3D tissue pretraining. With few training patients, it has the lowest average error among the forecasters we trained on the same data. Beyond serial histology, we will extend \ours to other 3D data acquired slice by slice at a cost for each slice, such as MRI, CT and seismic surveys, aiming to decide when the next slice is worth acquiring.

%% file: tables/s4_warpcopy.tex
\begin{table}[!t]
\centering
\caption{\textbf{Correcting residual misalignment barely changes the token score of copy.} Warp-copy aligns section $z$ to the true section $z{+}1$ with affine ECC~\cite{evangelidis2008ecc} or DIS optical flow~\cite{kroeger2016dis} before copying, so it sees the target and serves as an oracle (3{,}000 test pairs from 136 slides, intervals in \cref{tab:s_registration_ci_key}).}
\label{tab:s_warp}
\small
\setlength{\tabcolsep}{6pt}
\begin{tabular}{l c c c}
\toprule
Copy variant & Shift (px) & Token SS & Pixel SS \\
\midrule
Copy & -- & $0$ & $0$ \\
Warp, affine (ECC) & 2.0 & $-0.007$ & $+0.103$ \\
Warp, DIS flow, $\sigma{=}4$ & 3.4 & $-0.009$ & $+0.305$ \\
Warp, DIS flow, $\sigma{=}8$ & 3.2 & $+0.011$ & $+0.246$ \\
\midrule
\ours & -- & $+0.309$ & -- \\
\bottomrule
\end{tabular}

\smallskip
\parbox{\linewidth}{\footnotesize In the DIS rows, $\sigma$ is the standard deviation of the Gaussian that smooths the flow field, not the image blur of \cref{tab:s_pixel}. Shift is the median displacement of the warp, and pixel SS is the skill score on pixel MSE. Each of the two directions contributes 1{,}500 test patches.}
\end{table}

%% file: tables/s7_ensemble.tex
\begin{table*}[!t]
\centering
\caption{\textbf{Averaging samples leaves every generator below copy, and rescaling its change leaves it below ridge regression.} Eight samples per validation pair (1{,}000 pairs), scored as SS.}
\label{tab:s_ensemble}
\small
\setlength{\tabcolsep}{2pt}
\begin{tabular}{l ccccc cc cc}
\toprule
& \multicolumn{5}{c}{Token mean, $K$ samples} & \multicolumn{2}{c}{Pixel mean} & \multicolumn{2}{c}{Rescaled} \\
\cmidrule(lr){2-6}\cmidrule(lr){7-8}\cmidrule(lr){9-10}
Generator & 1 & 2 & 4 & 8 & $\infty$ & 4 & 8 & 1 & 8 \\
\midrule
SD1.5-ControlNet~\cite{rombach2022ldm,zhang2023controlnet} & $-1.23$ & $-0.76$ & $-0.52$ & $-0.41$ & $-0.29$ & $-1.49$ & $-1.73$ & $+0.098$ & $+0.158$ \\
CEKWorld 2D~\cite{kong2026cekworld} & $-2.62$ & $-2.11$ & $-1.86$ & $-1.74$ & $-1.61$ & $-2.53$ & $-2.60$ & $+0.070$ & $+0.092$ \\
CEKWorld 3D~\cite{kong2026cekworld} & $-2.43$ & $-1.98$ & $-1.68$ & $-1.56$ & $-1.44$ & $-2.90$ & $-2.95$ & $+0.063$ & $+0.084$ \\
\quad fine-tuned & $-0.96$ & $-0.57$ & $-0.38$ & $-0.29$ & $-0.19$ & $-1.13$ & $-1.34$ & $+0.105$ & $+0.164$ \\
\bottomrule
\end{tabular}

\smallskip
\parbox{\linewidth}{\footnotesize The first sample is the sample of Tab.~2 of the main paper and the others use independent initial noise. Token mean: CONCH~\cite{lu2024conch} tokens of the first $K$ samples, averaged. $K{=}1$ averages the SS of the eight single samples, whereas Tab.~2 scores the first alone. $\infty$: $(8\,\mathrm{SS}_8-\mathrm{SS}_1)/7$, an unbiased extrapolation to infinitely many samples (\cref{sec:s_peers}). Pixel mean: CONCH~\cite{lu2024conch} tokens of the average of the first $K$ images. Rescaled: $\mathbf{t}_z+\alpha(\hat{\mathbf{t}}_{z+1}-\mathbf{t}_z)$ for the sample of Tab.~2 (1) or the 8-sample token mean (8), with $\alpha$ as in \cref{tab:s_lowdata} from the other validation slides. Ridge regression scores $0.219$.}
\end{table*}

%% file: tables/s8_pixel.tex
\begin{table}[!t]
\centering
\caption{\textbf{In pixels, too, a sample of every generator scores below copy, and averaging samples beats copy only as far as blurring copy does.} The samples of \cref{tab:s_ensemble} on the 1{,}000 validation pairs, scored by RGB squared error and by LPIPS~\cite{zhang2018lpips}, each as SS against copy.}
\label{tab:s_pixel}
\small
\setlength{\tabcolsep}{0.5pt}
\begin{tabular}{@{}lcccc@{}}
\toprule
& \multicolumn{2}{c}{Squared pixel error} & \multicolumn{2}{c}{LPIPS} \\
\cmidrule(lr){2-3}\cmidrule(lr){4-5}
Forecast & 1 sample & Mean of 8 & 1 sample & Mean of 8 \\
\midrule
Copy & \multicolumn{2}{c}{$0$} & \multicolumn{2}{c}{$0$} \\
\quad blurred, $\sigma{=}1$ & \multicolumn{2}{c}{$+0.21$} & \multicolumn{2}{c}{$-0.38$} \\
\quad blurred, $\sigma{=}2$ & \multicolumn{2}{c}{$+0.33$} & \multicolumn{2}{c}{$-0.98$} \\
\quad blurred, $\sigma{=}4$ & \multicolumn{2}{c}{$+0.40$} & \multicolumn{2}{c}{$-1.56$} \\
\midrule
SD1.5-ControlNet~\cite{rombach2022ldm,zhang2023controlnet} & $-0.70$ & $+0.10$ & $-0.38$ & $-0.59$ \\
CEKWorld 2D~\cite{kong2026cekworld} & $-4.95$ & $-2.79$ & $-1.42$ & $-1.27$ \\
CEKWorld 3D~\cite{kong2026cekworld} & $-6.76$ & $-2.21$ & $-1.45$ & $-1.57$ \\
\quad fine-tuned & $-0.46$ & $+0.21$ & $-0.23$ & $-0.39$ \\
\bottomrule
\end{tabular}

\smallskip
\parbox{\linewidth}{\footnotesize RGB values lie in $[0,1]$, LPIPS uses AlexNet, and the errors are averaged per slide and then over slides, as for tokens. 1 sample: the sample of Tab.~2 of the main paper. Mean of 8: the pixel average of the eight samples. Blurred: section $z$ smoothed by a Gaussian of standard deviation $\sigma$ pixels.}
\end{table}

%% file: tables/s11_energy.tex
\begin{table}[t]
\centering
\caption{\textbf{Scored as sample sets, two generators beat copy through the spread of their samples, and copy with isotropic noise beats copy by a wider margin.} Fair energy score (ES)~\cite{gneiting2007scoring,ferro2014fair} of the eight samples of \cref{tab:s_ensemble} on the 1{,}000 validation pairs, as skill against copy (ESS, $0$ = copy).}
\label{tab:s_energy}
\footnotesize
\setlength{\tabcolsep}{2pt}
\begin{tabular}{l ccc}
\toprule
Forecast & Distance & Spread & ESS $\uparrow$ \\
\midrule
Copy & $1$ & $0$ & $0$ \\
\quad + noise, $r$ true change & $1.41$ & $0.71$ & $+0.293$ \\
\quad + noise, $r$ train mean & $1.41$ & $0.70$ & \cellcolor{first}$+0.290$ \\
SD1.5-ControlNet~\cite{rombach2022ldm,zhang2023controlnet} & $1.50$ & $0.69$ & \cellcolor{third}$+0.191$ \\
CEKWorld 2D~\cite{kong2026cekworld} & $1.92$ & $0.71$ & $-0.204$ \\
CEKWorld 3D~\cite{kong2026cekworld} & $1.85$ & $0.64$ & $-0.205$ \\
\quad fine-tuned & $1.40$ & $0.62$ & \cellcolor{second}$+0.218$ \\
\midrule
\ours & $0.83$ & $0$ & $+0.169$ \\
\bottomrule
\end{tabular}

\smallskip
\parbox{\linewidth}{\footnotesize Each $14{\times}14$ CONCH~\cite{lu2024conch} token grid is flattened to one vector. ESS $=1-\sum\mathrm{ES}/\sum\mathrm{ES}_\text{copy}$ over slides. Distance is the mean distance of a sample to the truth and spread the term that the ES subtracts, both divided by the ES of copy, so ESS $=1-{}$distance${}+{}$spread. The row with $r$ from the true change uses the target, so it is not ranked.}
\end{table}

%% file: tables/s1_lowdata.tex
\begin{table*}[!t]
\centering
\caption{\textbf{Every training fraction of the low-data study.} Test skill score~\cite{murphy1988skill} on COBRA~\cite{cobra,cobradata}, mean over the same four patient draws for every model. The 1\% and 2\% rows and panel (b) score direction 0 (4{,}000 test forecasts, matching the main paper); the 5\%, 10\% and 20\% rows score both directions (8{,}000 forecasts).}
\label{tab:s_lowdata}
\small
\setlength{\tabcolsep}{4pt}
\begin{tabular}{l ccc cc cc cc}
\toprule
& & & & \multicolumn{2}{c}{DINO-F} & & & \multicolumn{2}{c}{Wins vs $+$cal} \\
\cmidrule(lr){5-6}\cmidrule(lr){9-10}
Patients & Ridge & Direct & Direct $+$cal & raw & $+$cal & \ours w/o 3D & \textbf{\ours} & Direct & DINO-F \\
\midrule
1\% (4) & $+.192$ & $+.089$ & \cellcolor{third}$+.221$ & $+.096$ & \cellcolor{second}$+.224$ & $+.128$ & \cellcolor{first}$+.228$ & 4/4 & 3/4 \\
2\% (7) & $+.202$ & $+.139$ & \cellcolor{third}$+.234$ & $+.148$ & \cellcolor{second}$+.238$ & $+.159$ & \cellcolor{first}$+.243$ & 4/4 & 4/4 \\
5\% (18) & $+.211$ & $+.221$ & \cellcolor{first}$+.264$ & -- & -- & \cellcolor{third}$+.224$ & \cellcolor{second}$+.262$ & 1/4 & -- \\
10\% (36) & $+.214$ & \cellcolor{third}$+.267$ & \cellcolor{first}$+.287$ & -- & -- & $+.266$ & \cellcolor{second}$+.279$ & 0/4 & -- \\
20\% (73) & $+.215$ & \cellcolor{second}$+.287$ & \cellcolor{first}$+.299$ & -- & -- & $+.282$ & \cellcolor{second}$+.287$ & 0/4 & -- \\
\bottomrule
\end{tabular}
\\[6pt]
{\footnotesize (b) Residual start $\times$ 3D pretraining at 1\% and 2\%}\\[2pt]
\begin{tabular}{ll cc cc}
\toprule
& & \multicolumn{2}{c}{1\% (4)} & \multicolumn{2}{c}{2\% (7)} \\
\cmidrule(lr){3-4}\cmidrule(lr){5-6}
Head & 3D pretrained & raw & $+$cal & raw & $+$cal \\
\midrule
Residual on copy (\textbf{\ours}) & \cmark & \cellcolor{first}$+.228$ & \cellcolor{first}$+.233$ & \cellcolor{first}$+.243$ & \cellcolor{first}$+.244$ \\
Residual on copy & \cmark, depth order shuffled & \cellcolor{second}$+.209$ & $+.214$ & \cellcolor{second}$+.224$ & $+.226$ \\
Residual on copy & \xmark & \cellcolor{third}$+.128$ & $+.140$ & $+.159$ & $+.170$ \\
Direct & \cmark & $+.122$ & \cellcolor{third}$+.218$ & \cellcolor{third}$+.165$ & \cellcolor{third}$+.232$ \\
Direct & \xmark & $+.089$ & \cellcolor{second}$+.221$ & $+.139$ & \cellcolor{second}$+.234$ \\
\bottomrule
\end{tabular}

\smallskip
\parbox{\linewidth}{\footnotesize Direct is the direct transformer, the \ours architecture predicting $f(z{+}1)$ without the zero-initialized residual. $+$cal is the rescaled forecast $f(z)+\alpha\,\hat{\Delta}$ with one scalar $\alpha=\langle\hat{\Delta},\Delta\rangle/\lVert\hat{\Delta}\rVert^2$ fitted in closed form on validation pairs per model and draw, where $\hat{\Delta}=\hat f(z{+}1)-f(z)$ and $\Delta$ are the predicted and true token changes. DINO-F is DINO-Foresight~\cite{karypidis2025dinoforesight} (Tab.~2 of the main paper), trained at 1\% and 2\% only. Wins counts the draws in which raw \ours beats the rescaled direct transformer or the rescaled DINO-Foresight (point estimate). In the one draw at 1\% that is not counted as a win, the two are within $0.001$ SS and the paired interval includes zero.}
\end{table*}

%% file: tables/s2_design.tex
\begin{table}[!htb]
\centering
\caption{\textbf{A zero-initialized residual on copy speeds up training.} Validation SS at fixed steps (run-time validation scored on both directions) and final test SS (direction 0, 4{,}000 forecasts) on COBRA~\cite{cobra,cobradata}, trained on 5\% of the training patients (one draw).}
\label{tab:s_design}
\small
\setlength{\tabcolsep}{4pt}
\begin{tabular}{l ccc}
\toprule
Head & Step 500 & Step 1k & Test \\
\midrule
Direct $f(z{+}1)$              & $+0.013$ & $+0.155$ & $+0.207$ \\
Residual, default init         & $+0.021$ & $+0.148$ & $+0.206$ \\
\textbf{Residual, zero init}   & \cellcolor{first}$+0.169$ & \cellcolor{first}$+0.206$ & \cellcolor{first}$+0.212$ \\
\bottomrule
\end{tabular}

\smallskip
\parbox{\linewidth}{\footnotesize Direct is the direct transformer, which outputs $f(z{+}1)$ without the residual.}
\end{table}

%% file: tables/t2_principle.tex
\begin{table}[t]
\centering
\caption{\textbf{Forecasting in a frozen pathology feature space beats copy for all three architectures and both encoders.} Test SS on COBRA~\cite{cobra,cobradata}.}
\label{tab:principle}
\small
\setlength{\tabcolsep}{3pt}
\begin{tabular}{l cc}
\toprule
& \multicolumn{2}{c}{Skill vs copy (SS) $\uparrow$} \\
\cmidrule(lr){2-3}
Method & CONCH~\cite{lu2024conch} & UNI2-h~\cite{chen2024uni} \\
\midrule
Ridge (linear, local)        & $+0.216$ & \cellcolor{first}$+0.322$ \\
DINO-Foresight~\cite{karypidis2025dinoforesight} & $+0.299$ & $+0.297$ \\
\textbf{\ours}         & \cellcolor{first}$+0.305$ & $+0.289$ \\
\bottomrule
\end{tabular}

\smallskip
\parbox{\linewidth}{\footnotesize CONCH~\cite{lu2024conch}: $14{\times}14$ patch tokens, ridge on a $3{\times}3$ token neighborhood. UNI2-h~\cite{chen2024uni}: tile CLS tokens on a $2{\times}2$ grid, ridge as a per-tile map. DINO-Foresight~\cite{karypidis2025dinoforesight} is our re-implementation on these tokens.}
\end{table}

%% file: tables/s6b_sixfold.tex
\begin{table*}[t]
\centering
\caption{\textbf{\ours beats copy on every held-out biopsy at every spacing, and ridge regression on average.} Each column trains on four biopsies, validates on a fifth and tests on the named one.}
\label{tab:s_sixfold}
\small
\setlength{\tabcolsep}{3pt}
\begin{tabular}{l c c c c c c c c}
\toprule
 & $\Delta z$ & c027\_E & c039\_C & c008\_F & c014\_D & c017\_D & c031\_B & Mean \\
 & (\textmu m) & \multicolumn{6}{c}{test biopsy} & \\
\midrule
SS of \ours & 100 & $\mathbf{+0.317}$ & $\mathbf{+0.355}$ & $\mathbf{+0.359}$ & $\mathbf{+0.368}$ & $\mathbf{+0.374}$ & $\mathbf{+0.357}$ & $\mathbf{+0.355}$ \\
 & 200 & $\mathbf{+0.349}$ & $\mathbf{+0.368}$ & $\mathbf{+0.358}$ & $\mathbf{+0.371}$ & $\mathbf{+0.359}$ & $\mathbf{+0.354}$ & $\mathbf{+0.360}$ \\
 & 300 & $\mathbf{+0.380}$ & $\mathbf{+0.377}$ & $\mathbf{+0.358}$ & $\mathbf{+0.362}$ & $\mathbf{+0.348}$ & $\mathbf{+0.343}$ & $\mathbf{+0.361}$ \\
\addlinespace[2pt]
Ridge on tokens & 100 & $+0.287$ & $+0.328$ & $+0.343$ & $+0.331$ & $+0.331$ & $+0.324$ & $+0.324$ \\
 & 200 & $+0.318$ & $+0.346$ & $+0.363$ & $+0.343$ & $+0.328$ & $+0.331$ & $+0.338$ \\
 & 300 & $+0.344$ & $+0.349$ & $+0.368$ & $+0.343$ & $+0.318$ & $+0.333$ & $+0.343$ \\
\addlinespace[2pt]
Repeated & 100 & $+0.333$ & $+0.359$ & $+0.361$ & $+0.376$ & $+0.368$ & $+0.363$ & $+0.360$ \\
 & 200 & $+0.357$ & $+0.367$ & $+0.356$ & $+0.385$ & $+0.344$ & $+0.363$ & $+0.362$ \\
 & 300 & $+0.347$ & $+0.356$ & $+0.305$ & $+0.377$ & $+0.320$ & $+0.316$ & $+0.337$ \\
\midrule
$\rho$ across pairs, \ours & 100 & $0.245$ & $0.368$ & $0.287$ & $0.296$ & $0.670$ & $0.456$ & $0.387$ \\
 & 200 & $0.151$ & $0.369$ & $0.271$ & $0.271$ & $0.334$ & $0.397$ & $0.299$ \\
 & 300 & $0.243$ & $0.318$ & $0.232$ & $0.206$ & $0.139$ & $0.316$ & $0.243$ \\
\midrule
$\rho$ within a pair, \ours & 100 & $\mathbf{0.359}$ & $\mathbf{0.370}$ & $\mathbf{0.370}$ & $\mathbf{0.333}$ & $\mathbf{0.381}$ & $\mathbf{0.378}$ & $\mathbf{0.365}$ \\
 & 200 & $\mathbf{0.387}$ & $\mathbf{0.379}$ & $\mathbf{0.378}$ & $\mathbf{0.344}$ & $\mathbf{0.380}$ & $\mathbf{0.362}$ & $\mathbf{0.371}$ \\
 & 300 & $\mathbf{0.400}$ & $\mathbf{0.364}$ & $\mathbf{0.355}$ & $\mathbf{0.325}$ & $\mathbf{0.374}$ & $\mathbf{0.336}$ & $\mathbf{0.359}$ \\
\addlinespace[2pt]
\quad Cue from $z$ alone & 100 & $0.227$ & $0.186$ & $0.161$ & $0.077$ & $0.203$ & $0.174$ & $0.171$ \\
 & 200 & $0.186$ & $0.170$ & $0.108$ & $0.046$ & $0.192$ & $0.137$ & $0.140$ \\
 & 300 & $0.144$ & $0.161$ & $0.097$ & $0.070$ & $0.169$ & $0.114$ & $0.126$ \\
\addlinespace[2pt]
\quad Ridge on tokens & 100 & $0.373$ & $0.371$ & $0.351$ & $0.341$ & $0.370$ & $0.368$ & $0.362$ \\
 & 200 & $0.399$ & $0.393$ & $0.373$ & $0.355$ & $0.382$ & $0.379$ & $0.380$ \\
 & 300 & $0.422$ & $0.401$ & $0.357$ & $0.364$ & $0.378$ & $0.360$ & $0.380$ \\
\bottomrule
\end{tabular}

\smallskip
\parbox{\linewidth}{\footnotesize The first column is the single-biopsy deeper-level test of \cref{sec:s_deeper}. Repeated applies the 45\,\textmu m predictor 2, 4, and 7 times ($\approx$90, 179, and 314\,\textmu m). $\rho$ across pairs is the Spearman correlation of predicted and true change size over the test pairs. Within a pair, it is the same correlation over the tissue tokens of each pair, median over pairs. Cue is the better cue from section $z$ alone. All rows score the deeper plane from the shallower one, except $\rho$ across pairs, which uses both directions. Differences in the text are computed before rounding.}
\end{table*}

%% file: tables/s10_compute.tex
\begin{table}[tp]
\centering
\caption{\textbf{In batches, the pixel generators take 139 to 270\,ms per forecast and the feature-space models under 0.3\,ms, plus 1.0\,ms for the CONCH~\cite{lu2024conch} encoding.} Parameters in millions (trained, fitted for ridge, or frozen), training hours on one A100, and median inference time per pair after warm-up, at batch 1 and batched.}
\label{tab:s_compute}
\small
\setlength{\tabcolsep}{2pt}
\begin{tabular}{l rr r rr}
\toprule
& \multicolumn{2}{c}{Params (M)} & Train & \multicolumn{2}{c}{ms per pair} \\
\cmidrule(lr){2-3}\cmidrule(lr){5-6}
Method & Trained & Frozen & (h) & Batch 1 & Batched \\
\midrule
Copy, null & 0 & 0 & 0 & 0 & 0 \\
\midrule
SD1.5-ControlNet & 872.1 & 555.4 & 2.4 & 2{,}286 & 139 \\
CEKWorld 2D & 872.1 & 555.4 & 25.5 & 4{,}522 & 270 \\
CEKWorld 3D & 872.1 & 555.4 & 13.6 & 4{,}530 & 270 \\
\quad fine-tuned & 872.1 & 555.4 & 13.6+27.7 & 2{,}287 & 139 \\
\midrule
Ridge & 2.0 & 0 & -- & 0.19 & 0.06 \\
DINO-Foresight & 22.9 & 0 & 3.2 & 6.2 & 0.29 \\
Direct transformer & 19.8 & 0 & 2.4 & 3.6 & 0.09 \\
\midrule
\textbf{\ours} & 19.8 & 0 & 1.8+1.0 & 3.6 & 0.09 \\
\quad w/o 3D & 19.8 & 0 & 1.4 & 3.6 & 0.09 \\
\midrule
CONCH & 0 & 86.3 & 0.4+0.3 & 4.5 & 1.0 \\
\bottomrule
\end{tabular}

\smallskip
\parbox{\linewidth}{\footnotesize Training time is the wall-clock hours of one run on one NVIDIA A100 (80\,GB) from the training logs, pretraining + fine-tuning. Some runs shared their GPU with other jobs, and the ridge fit was not timed. SD1.5-ControlNet counts until step 7{,}500, the 480k-image budget, and CEKWorld trains on one sequence per step, as in its code. Inference is measured on an idle A100 in bfloat16 (ridge: float32, CONCH: float16), batched as 256 pairs in feature space and 64 otherwise, with 50 DDIM steps and the VAE decoder for the generators. Guidance 9 runs the UNet twice per step for CEKWorld 2D and 3D. Copy and the feature-space models also encode section $z$ with CONCH (last row: per section, and in the training column: encoding the skin pairs + the 3D pairs).}
\end{table}

%% file: tables/s5_tumour.tex
\begin{table*}[!t]
\centering
\caption{\textbf{Under automatic labels, the forecast features keep tumor signal, beating copy and smoothed copy where tumor disappears and matching smoothed copy where tumor appears.} A linear probe on CONCH~\cite{lu2024conch} tokens reads each forecast, and the labels come not from pathologist outlines but from a linear probe on H-optimus-1~\cite{scalbert2026hoptimus1} tokens, trained on 136 of the 196 COBRA~\cite{cobra,cobradata} resections with tumor annotations and applied to the true adjacent section (test split, 4{,}000 patches of 107 patients, each forecast from the unwarped section).}
\label{tab:s_tumour}
\small
\setlength{\tabcolsep}{6pt}
\begin{tabular}{l c c c c c}
\toprule
Tumor map from & All tokens & Appears & Disappears & Patch & Brier \\
\midrule
Copy of section $z$ & $99.34$ & $96.32$ & $87.03$ & $98.50$ & $0.0178$ \\
Copy, Gaussian-smoothed & \cellcolor{third}$99.43$ & \cellcolor{second}$96.84$ & $87.62$ & $98.48$ & \cellcolor{second}$0.0167$ \\
Ridge on tokens & $99.41$ & $96.71$ & \cellcolor{third}$87.69$ & \cellcolor{third}$98.65$ & $0.0171$ \\
\ours w/o 3D pretraining & \cellcolor{first}$99.44$ & \cellcolor{third}$96.83$ & \cellcolor{second}$88.40$ & \cellcolor{second}$98.69$ & \cellcolor{second}$0.0167$ \\
\textbf{\ours} & \cellcolor{first}$99.44$ & \cellcolor{first}$96.86$ & \cellcolor{first}$88.62$ & \cellcolor{first}$98.75$ & \cellcolor{first}$0.0166$ \\
\midrule
\textcolor{gray}{True adjacent-section tokens} & \textcolor{gray}{$99.33$} & \textcolor{gray}{$96.83$} & \textcolor{gray}{$89.58$} & \textcolor{gray}{$98.61$} & \textcolor{gray}{$0.0180$} \\
\bottomrule
\end{tabular}

\smallskip
\parbox{\linewidth}{\footnotesize A token counts when tissue covers at least half of its cell in both sections. \emph{Appears}: tokens without tumor in section $z$. \emph{Disappears}: tokens with tumor in section $z$. \emph{Patch}: at least 4 tumor tokens in the patch. AUROC is $\times100$, and the Brier score is computed on all tokens after a logistic calibration fitted on 51 validation patients (lower is better). The true adjacent-section tokens use the target and serve as a reference.}
\end{table*}

%% file: tables/s9_patient.tex
\begin{table}[!htbp]
\centering
\caption{\textbf{Resampling patients instead of slides changes no comparison named in the text.} 1{,}000 bootstrap resamples of the 139 test slides, or of the 107 test patients with all slides of a drawn patient, with the same point estimates, scored on the pre-rescoring both-direction batch of each test pair (8{,}000 directed forecasts; slide-vs.-patient sensitivity check).}
\label{tab:s_patient}
\small
\setlength{\tabcolsep}{3pt}
\begin{tabular}{l ccc c}
\toprule
& & \multicolumn{2}{c}{Clear of zero} & \\
\cmidrule(lr){3-4}
Comparison set & Paired & Slides & Both & Shift \\
\midrule
Low data, 1\% & 72 & 72 & 72 & 0.0013 \\
Low data, 2\% & 72 & 72 & 72 & 0.0011 \\
Low data, 5\% & 76 & 67 & 67 & 0.0007 \\
Low data, 10\% & 72 & 70 & 70 & 0.0006 \\
Low data, 20\% & 72 & 58 & 57 & 0.0003 \\
DINO-Foresight, 1\% & 16 & 15 & 15 & 0.0013 \\
DINO-Foresight, 2\% & 16 & 16 & 16 & 0.0017 \\
Full data (main Tab.~2) & 4 & 3 & 3 & 0.0003 \\
Within-pair $\rho$ (\cref{sec:s_deeper}) & 2 & 2 & 2 & 0.0018 \\
\bottomrule
\end{tabular}

\smallskip
\parbox{\linewidth}{\footnotesize Test set. Low data: 4 draws per fraction. Paired means differences between two forecasters on the same resample. In the low-data block, \ours, raw and rescaled, is compared against every other model, and against DINO-Foresight~\cite{karypidis2025dinoforesight}, raw and rescaled, in each of the 4 draws, which gives 16 per fraction, of which the text quotes raw \ours against rescaled DINO-Foresight. Clear: the CI excludes zero for slides, and for both slides and patients. Shift: the largest change of any CI bound, of an SS or a paired difference.}
\end{table}

%% file: tables/s15_ci_lowdata_compact.tex
\begin{table*}[t]
\centering\footnotesize
\caption{\textbf{\ours has a higher point estimate than both rescaled direct transformers in all eight low-data draws (significant in 8/8 and 7/8) and beats rescaled DINO-Foresight in seven of eight.} Paired SS differences with 95\% slide-bootstrap CIs compare the unscaled \ours with rescaled (+cal) models, and Direct + 3D shares its 3D pretraining.}
\label{tab:s_ci_lowdata}
\begin{tabular*}{\textwidth}{@{\extracolsep{\fill}}llcccc@{}}
\toprule
Training & Comparison & Draw 1 & Draw 2 & Draw 3 & Draw 4 \\
\midrule
1\% (4) & \ours $-$ direct (+cal) & $+0.0028$ [$-.0003$, .0059] & $+0.010$ [.007, .012] & $+0.007$ [.005, .010] & $+0.008$ [.005, .010] \\
1\% (4) & \ours $-$ direct + 3D (+cal) & $+0.006$ [.004, .009] & $+0.012$ [.010, .015] & $+0.009$ [.006, .011] & $+0.011$ [.009, .013] \\
1\% (4) & \ours $-$ DINO-F (+cal) & $-0.0009$ [$-.0043$, .0022] & $+0.008$ [.006, .010] & $+0.003$ [.001, .006] & $+0.006$ [.003, .009] \\
2\% (7) & \ours $-$ direct (+cal) & $+0.011$ [.009, .012] & $+0.005$ [.004, .007] & $+0.008$ [.005, .011] & $+0.012$ [.010, .013] \\
2\% (7) & \ours $-$ direct + 3D (+cal) & $+0.014$ [.012, .015] & $+0.008$ [.006, .010] & $+0.009$ [.007, .011] & $+0.013$ [.011, .015] \\
2\% (7) & \ours $-$ DINO-F (+cal) & $+0.009$ [.006, .011] & $+0.004$ [.002, .006] & $+0.003$ [.001, .006] & $+0.006$ [.004, .007] \\
\bottomrule
\end{tabular*}
\end{table*}

%% file: tables/s14_ci_main_compact.tex
\begin{table}[!htbp]
\centering\small
\caption{\textbf{With all patients, \ours beats ridge regression and DINO-Foresight but trails the direct transformer.} SS differences resample slides and Spearman correlations resample patients, 1,000 times each (4,000 test pairs, direction 0).}
\label{tab:s_ci_main}
\setlength{\tabcolsep}{3pt}
\begin{tabular}{@{}lrr@{}}
\toprule
Comparison & $\Delta$SS & 95\% CI \\
\midrule
\ours $-$ ridge & $+0.089$ & [.086, .092] \\
\ours $-$ w/o 3D pretraining & $+0.0006$ & [$-.0001$, .0013] \\
\ours $-$ DINO-Foresight & $+0.005$ & [.003, .008] \\
\ours $-$ direct transformer & $-0.014$ & [$-.016$, $-.012$] \\
\midrule
Ranking of change size (Spearman) & $\rho$ & 95\% CI \\
\midrule
\ours & $0.813$ & [.789, .833] \\
Direct transformer & $0.829$ & [.799, .851] \\
DINO-Foresight & $0.818$ & [.787, .844] \\
Ridge & $0.750$ & [.713, .784] \\
Strongest single input-only cue & $0.545$ & [.480, .611] \\
\ours $-$ direct transformer & $-0.015$ & [$-.028$, $-.0004$] \\
\ours $-$ DINO-Foresight & $-0.005$ & [$-.020$, .013] \\
\ours $-$ ridge & $+0.064$ & [.038, .090] \\
\ours $-$ strongest single cue & $+0.269$ & [.206, .327] \\
\bottomrule
\end{tabular}
\end{table}

%% file: tables/s_resolution_ci_key.tex
\begin{table}[t]
\centering
\small
\caption{\textbf{\ours beats ridge at all three CONCH grid sizes, but not at $2\times2$ on UNI2-h.} The three CONCH rows score both directions of each test pair (8{,}000 forecasts) and the UNI2-h row scores the forecast from the unwarped section only (4{,}000 forecasts), as in the main paper. The $2\times2$ row below uses the paired $1\times1$ ridge comparison (whereas the $3\times3$ ridge comparison at $2\times2$ in \cref{sec:s_resolution} is unpaired); differences are computed before rounding.}
\label{tab:s_resolution_ci_key}
\begin{tabular}{@{}lrr@{}}
\toprule
Quantity & Estimate & 95\% CI \\
\midrule
$14{\times}14$, \ours w/o 3D $-$ ridge & $+0.090$ & [.088, .091] \\
$7{\times}7$, \ours w/o 3D $-$ ridge & $+0.079$ & [.077, .082] \\
$2{\times}2$, \ours w/o 3D $-$ ridge & $+0.028$ & [.019, .035] \\
$2{\times}2$, UNI2-h, \ours $-$ ridge & $-0.033$ & [$-.038$, $-.028$] \\
\bottomrule
\end{tabular}
\end{table}

%% file: tables/s_sampling_ci_key.tex
\begin{table}[t]
\centering
\small
\caption{\textbf{Only rescaling lifts a generator above copy.} Token SS of $K$-sample token means on the 1{,}000 validation pairs, scored in the direction that forecasts from the undeformed section (1{,}000 forecasts) as in the main paper, with ft.\ for fine-tuned.}
\label{tab:s_sampling_ci_key}
\begin{tabular}{@{}lrr@{}}
\toprule
Forecast & SS & 95\% CI \\
\midrule
SD1.5-ControlNet, $K{=}8$ & $-0.41$ & [$-.44$, $-.37$] \\
SD1.5-ControlNet, $K{\to}\infty$ & $-0.29$ & [$-.32$, $-.26$] \\
CEKWorld 3D ft., $K{=}8$ & $-0.29$ & [$-.32$, $-.26$] \\
CEKWorld 3D ft., $K{\to}\infty$ & $-0.19$ & [$-.22$, $-.16$] \\
CEKWorld 3D ft., rescaled, $K{=}8$ & $+0.164$ & [.160, .169] \\
\bottomrule
\end{tabular}
\end{table}

%% file: tables/s_registration_ci_key.tex
\begin{table}[t]
\centering
\small
\caption{\textbf{Warping copy barely changes its score.} Warps use target information and are oracle controls (3,000 directed test pairs, 1,500 per direction).}
\label{tab:s_registration_ci_key}
\setlength{\tabcolsep}{2pt}
\begin{tabular}{@{}lrr@{}}
\toprule
Comparison & Token SS & 95\% CI \\
\midrule
Warp-copy (affine) & $-0.007$ & [$-.009$, $-.004$] \\
\ours $-$ warp-copy (affine) & $+0.315$ & [.311, .319] \\
Warp-copy (DIS, $\sigma{=}8$) & $+0.011$ & [.006, .017] \\
\ours $-$ warp-copy (DIS, $\sigma{=}8$) & $+0.297$ & [.290, .304] \\
\bottomrule
\end{tabular}
\end{table}

%% file: tables/s_tumour_ci_key.tex
\begin{table}[tbp]
\centering\small
\caption{\textbf{The forecast features of \ours keep more tumor signal than copy and ridge regression, both where tumor appears and where it disappears.} AUROC differences in percentage points resample test patients, and the labels are model-derived, not pathologist-annotated.}
\label{tab:s_tumour_ci_key}
\begin{tabular}{@{}lrr@{}}
\toprule
Target and comparison & $\Delta$AUROC (pp) & 95\% CI (pp) \\
\midrule
Appearing tumor, vs. copy & $+0.54$ & [0.34, 0.77] \\
Disappearing tumor, vs. copy & $+1.59$ & [0.99, 2.27] \\
Appearing tumor, vs. ridge & $+0.15$ & [0.03, 0.28] \\
Disappearing tumor, vs. ridge & $+0.93$ & [0.43, 1.42] \\
\bottomrule
\end{tabular}
\vspace*{0.35\textheight}
\end{table}

%% file: tables/s_depth_ci_key.tex
\begin{table}[tbp]
\centering\small
\caption{\textbf{At 100--300\,\textmu m, \ours beats ridge regression on average, and repeated 45\,\textmu m prediction at 300\,\textmu m.} Paired differences resample the six held-out biopsies, and \emph{repeated} applies the 45\,\textmu m predictor iteratively.}
\label{tab:s_depth_ci_key}
\begin{tabular}{@{}lrr@{}}
\toprule
Quantity & Estimate & 95\% CI \\
\midrule
\ours SS, 100\,\textmu m & $+0.355$ & [.340, .367] \\
\ours SS, 200\,\textmu m & $+0.360$ & [.354, .366] \\
\ours SS, 300\,\textmu m & $+0.361$ & [.351, .372] \\
\addlinespace[2pt]
$\Delta$SS vs.\ ridge, 100\,\textmu m & $+0.031$ & [.024, .037] \\
$\Delta$SS vs.\ ridge, 200\,\textmu m & $+0.022$ & [.011, .029] \\
$\Delta$SS vs.\ ridge, 300\,\textmu m & $+0.019$ & [.005, .029] \\
\addlinespace[2pt]
$\Delta$SS vs.\ repeated, 100\,\textmu m & $-0.005$ & [$-.010$, .001] \\
$\Delta$SS vs.\ repeated, 200\,\textmu m & $-0.002$ & [$-.009$, .006] \\
$\Delta$SS vs.\ repeated, 300\,\textmu m & $+0.024$ & [.007, .038] \\
\addlinespace[2pt]
Spatial $\Delta\rho$ vs.\ ridge, 100\,\textmu m & $+0.003$ & [$-.006$, .012] \\
Spatial $\Delta\rho$ vs.\ ridge, 200\,\textmu m & $-0.009$ & [$-.014$, $-.002$] \\
Spatial $\Delta\rho$ vs.\ ridge, 300\,\textmu m & $-0.021$ & [$-.033$, $-.010$] \\
\bottomrule
\end{tabular}
\end{table}

%% file: tables/s_energy_ci_key.tex
\begin{table}[t]
\centering
\small
\caption{\textbf{Copy with noise scores highest.} A positive ESS on 1,000 validation pairs does not imply positive point-forecast SS.}
\label{tab:s_energy_ci_key}
\begin{tabular}{@{}lrr@{}}
\toprule
Forecast & ESS & 95\% CI \\
\midrule
Copy + noise, $r$ train mean & $+0.290$ & [.289, .290] \\
SD1.5-ControlNet & $+0.191$ & [.181, .202] \\
CEKWorld 3D fine-tuned & $+0.218$ & [.208, .228] \\
\ours & $+0.169$ & [.166, .171] \\
\bottomrule
\end{tabular}
\end{table}

%% file: main.bbl
\begin{thebibliography}{73}
\providecommand{\natexlab}[1]{#1}
\providecommand{\url}[1]{\texttt{#1}}
\expandafter\ifx\csname urlstyle\endcsname\relax
  \providecommand{\doi}[1]{doi: #1}\else
  \providecommand{\doi}{doi: \begingroup \urlstyle{rm}\Url}\fi

\bibitem[Assran et~al.(2025)Assran, Bardes, Fan, et~al.]{assran2025vjepa2}
Mido Assran, Adrien Bardes, David Fan, et~al.
\newblock {V-JEPA} 2: Self-supervised video models enable understanding,
  prediction and planning.
\newblock \emph{arXiv preprint arXiv:2506.09985}, 2025.

\bibitem[Baldassarre et~al.(2025)Baldassarre, Szafraniec, Terver,
  et~al.]{baldassarre2025dinoworld}
Federico Baldassarre, Marc Szafraniec, Basile Terver, et~al.
\newblock Back to the features: {DINO} as a foundation for video world models.
\newblock \emph{arXiv preprint arXiv:2507.19468}, 2025.

\bibitem[{Black Forest Labs}(2024)]{bfl2024flux}
{Black Forest Labs}.
\newblock {FLUX}.
\newblock \url{https://github.com/black-forest-labs/flux}, 2024.

\bibitem[Borovec et~al.(2020)Borovec, Kybic, Arganda-Carreras,
  et~al.]{borovec2020anhir}
Jiri Borovec, Jan Kybic, Ignacio Arganda-Carreras, et~al.
\newblock {ANHIR}: Automatic non-rigid histological image registration
  challenge.
\newblock \emph{IEEE Transactions on Medical Imaging}, 39\penalty0
  (10):\penalty0 3042--3052, 2020.

\bibitem[Chen et~al.(2025)Chen, Cai, Chen, et~al.]{chen2025dcae}
Junyu Chen, Han Cai, Junsong Chen, et~al.
\newblock Deep compression autoencoder for efficient high-resolution diffusion
  models.
\newblock In \emph{ICLR}, 2025.

\bibitem[Chen et~al.(2024)Chen, Ding, Lu, et~al.]{chen2024uni}
Richard~J. Chen, Tong Ding, Ming~Y. Lu, et~al.
\newblock Towards a general-purpose foundation model for computational
  pathology.
\newblock \emph{Nature Medicine}, 30\penalty0 (3):\penalty0 850--862, 2024.

\bibitem[Chen et~al.(2016)Chen, Xu, Zhang, et~al.]{chen2016checkpointing}
Tianqi Chen, Bing Xu, Chiyuan Zhang, et~al.
\newblock Training deep nets with sublinear memory cost.
\newblock \emph{arXiv preprint arXiv:1604.06174}, 2016.

\bibitem[Cho et~al.(2026)Cho, Park, Kim, et~al.]{cho2026spatial}
Yesung Cho, Ji~Hwan Park, Chan~Il Kim, et~al.
\newblock {AI}-guided deep visual proteomics reveals recurrence-associated
  morpho-molecular signatures within triple-negative breast cancers.
\newblock \emph{arXiv preprint arXiv:2608.03145}, 2026.

\bibitem[de~Haan et~al.(2021)de~Haan, Zhang, Zuckerman,
  et~al.]{dehaan2021special}
Kevin de Haan, Yijie Zhang, Jonathan~E. Zuckerman, et~al.
\newblock Deep learning-based transformation of {H\&E} stained tissues into
  special stains.
\newblock \emph{Nature Communications}, 12\penalty0 (1):\penalty0 4884, 2021.

\bibitem[Ding et~al.(2025)Ding, Zhang, Shang, Zhang, Zong, Feng, Yuan, Su, Li,
  Sukiennik, Xu, and Li]{ding2025survey}
Jingtao Ding, Yunke Zhang, Yu Shang, Yuheng Zhang, Zefang Zong, Jie Feng, Yuan
  Yuan, Hongyuan Su, Nian Li, Nicholas Sukiennik, Fengli Xu, and Yong Li.
\newblock Understanding world or predicting future? {A} comprehensive survey of
  world models.
\newblock \emph{ACM Computing Surveys}, 58\penalty0 (3):\penalty0 1--38, 2025.

\bibitem[Disch et~al.(2025)Disch, Kirchhoff, Peretzke, et~al.]{disch2025tfm}
Nico~Albert Disch, Yannick Kirchhoff, Robin Peretzke, et~al.
\newblock Temporal flow matching for learning spatio-temporal trajectories in
  {4D} longitudinal medical imaging.
\newblock \emph{arXiv preprint arXiv:2508.21580}, 2025.

\bibitem[Dosovitskiy et~al.(2021)Dosovitskiy, Beyer, Kolesnikov,
  et~al.]{dosovitskiy2021vit}
Alexey Dosovitskiy, Lucas Beyer, Alexander Kolesnikov, et~al.
\newblock An image is worth 16x16 words: Transformers for image recognition at
  scale.
\newblock In \emph{ICLR}, 2021.

\bibitem[El~Sharouni et~al.(2022)El~Sharouni, van Diest, and
  Blokx]{elsharouni2022think}
Mary-Ann El~Sharouni, Paul~J. van Diest, and Willeke A.~M. Blokx.
\newblock Superficial basal cell carcinoma, think deeper: Step sectioning of
  skin biopsy specimens yields 14\% more aggressive subtypes.
\newblock \emph{PLOS ONE}, 17\penalty0 (1):\penalty0 e0256149, 2022.

\bibitem[Evangelidis and Psarakis(2008)]{evangelidis2008ecc}
Georgios~D. Evangelidis and Emmanouil~Z. Psarakis.
\newblock Parametric image alignment using enhanced correlation coefficient
  maximization.
\newblock \emph{IEEE Transactions on Pattern Analysis and Machine
  Intelligence}, 30\penalty0 (10):\penalty0 1858--1865, 2008.

\bibitem[Falcon and {The PyTorch Lightning team}(2019)]{falcon2019lightning}
William Falcon and {The PyTorch Lightning team}.
\newblock {PyTorch Lightning}.
\newblock \url{https://doi.org/10.5281/zenodo.3828935}, 2019.

\bibitem[Ferro(2014)]{ferro2014fair}
Christopher A.~T. Ferro.
\newblock Fair scores for ensemble forecasts.
\newblock \emph{Quarterly Journal of the Royal Meteorological Society},
  140\penalty0 (683):\penalty0 1917--1923, 2014.

\bibitem[Fischler and Bolles(1981)]{fischler1981ransac}
Martin~A. Fischler and Robert~C. Bolles.
\newblock Random sample consensus: A paradigm for model fitting with
  applications to image analysis and automated cartography.
\newblock \emph{Communications of the ACM}, 24\penalty0 (6):\penalty0 381--395,
  1981.

\bibitem[Geijs et~al.(2024)Geijs, Dooper, Aswolinskiy, et~al.]{cobra}
Daan~J. Geijs, Stephan Dooper, Witali Aswolinskiy, et~al.
\newblock Detection and subtyping of basal cell carcinoma in whole-slide
  histopathology using weakly-supervised learning.
\newblock \emph{Medical Image Analysis}, 93:\penalty0 103063, 2024.

\bibitem[Giacomelli et~al.(2016)Giacomelli, Husvogt, Vardeh,
  et~al.]{giacomelli2016virtual}
Michael~G. Giacomelli, Lennart Husvogt, Hilde Vardeh, et~al.
\newblock Virtual hematoxylin and eosin transillumination microscopy using
  epi-fluorescence imaging.
\newblock \emph{PLOS ONE}, 11\penalty0 (8):\penalty0 e0159337, 2016.

\bibitem[Glaser et~al.(2017)Glaser, Reder, Chen, et~al.]{glaser2017otls}
Adam~K. Glaser, Nicholas~P. Reder, Ye Chen, et~al.
\newblock Light-sheet microscopy for slide-free non-destructive pathology of
  large clinical specimens.
\newblock \emph{Nature Biomedical Engineering}, 1\penalty0 (7):\penalty0 0084,
  2017.

\bibitem[Gneiting and Raftery(2007)]{gneiting2007scoring}
Tilmann Gneiting and Adrian~E. Raftery.
\newblock Strictly proper scoring rules, prediction, and estimation.
\newblock \emph{Journal of the American Statistical Association}, 102\penalty0
  (477):\penalty0 359--378, 2007.

\bibitem[Gu et~al.(2026)Gu, Gu, Zhang, et~al.]{gu2026p3}
Xingrui Gu, Hanxue Gu, Yuxiang Zhang, et~al.
\newblock Patient, place, prior ({P}$^3$): What counts as personalization in
  medical world models?
\newblock In \emph{NeurIPS Workshop on Physical Understanding for
  Decision-Making}, 2026.

\bibitem[Ha and Schmidhuber(2018)]{ha2018worldmodels}
David Ha and J{\"u}rgen Schmidhuber.
\newblock Recurrent world models facilitate policy evolution.
\newblock In \emph{NeurIPS}, 2018.

\bibitem[Ho and Salimans(2022)]{ho2022cfg}
Jonathan Ho and Tim Salimans.
\newblock Classifier-free diffusion guidance.
\newblock \emph{arXiv preprint arXiv:2207.12598}, 2022.

\bibitem[Joshi et~al.(2025)Joshi, Forjaz, Han, et~al.]{joshi2025interpolai}
Saurabh Joshi, Andr{\'e} Forjaz, Kyu~Sang Han, et~al.
\newblock {InterpolAI}: Deep learning-based optical flow interpolation and
  restoration of biomedical images for improved {3D} tissue mapping.
\newblock \emph{Nature Methods}, 22\penalty0 (7):\penalty0 1556--1567, 2025.

\bibitem[Joshi et~al.(2026)Joshi, Tsirikoglou, Lang, et~al.]{joshi2026dtcs}
Smriti Joshi, Apostolia Tsirikoglou, Daniel~M. Lang, et~al.
\newblock Dense temporal contrast synthesis via conditioned latent transport.
\newblock \emph{arXiv preprint arXiv:2607.29394}, 2026.

\bibitem[Karypidis et~al.(2025)Karypidis, Kakogeorgiou, Gidaris,
  et~al.]{karypidis2025dinoforesight}
Efstathios Karypidis, Ioannis Kakogeorgiou, Spyros Gidaris, et~al.
\newblock {DINO-Foresight}: Looking into the future with {DINO}.
\newblock In \emph{NeurIPS}, 2025.

\bibitem[Kerssies et~al.(2026)Kerssies, Berton, He,
  et~al.]{kerssies2026deltatok}
Tommie Kerssies, Gabriele Berton, Ju He, et~al.
\newblock A frame is worth one token: Efficient generative world modeling with
  delta tokens.
\newblock In \emph{CVPR}, 2026.

\bibitem[Kiemen et~al.(2022)Kiemen, Braxton, Grahn, et~al.]{kiemen2022coda}
Ashley~L. Kiemen, Alicia~M. Braxton, Mia~P. Grahn, et~al.
\newblock {CODA}: Quantitative {3D} reconstruction of large tissues at cellular
  resolution.
\newblock \emph{Nature Methods}, 19\penalty0 (11):\penalty0 1490--1499, 2022.

\bibitem[Kingma and Ba(2015)]{kingma2015adam}
Diederik~P. Kingma and Jimmy Ba.
\newblock Adam: A method for stochastic optimization.
\newblock In \emph{ICLR}, 2015.

\bibitem[Kingma and Welling(2014)]{kingma2014vae}
Diederik~P. Kingma and Max Welling.
\newblock Auto-encoding variational bayes.
\newblock In \emph{ICLR}, 2014.

\bibitem[Kong et~al.(2026)Kong, He, Xia, et~al.]{kong2026cekworld}
Jindi Kong, Yuting He, Cong Xia, et~al.
\newblock {MRI} contrast enhancement kinetics world model.
\newblock In \emph{CVPR}, pages 1288--1299, 2026.

\bibitem[Kroeger et~al.(2016)Kroeger, Timofte, Dai, et~al.]{kroeger2016dis}
Till Kroeger, Radu Timofte, Dengxin Dai, et~al.
\newblock Fast optical flow using dense inverse search.
\newblock In \emph{ECCV}, pages 471--488, 2016.

\bibitem[LeCun(2022)]{lecun2022path}
Yann LeCun.
\newblock A path towards autonomous machine intelligence.
\newblock OpenReview, version 0.9.2, 2022.

\bibitem[Leng et~al.(2025)Leng, Singh, Hou, et~al.]{leng2025repae}
Xingjian Leng, Jaskirat Singh, Yunzhong Hou, et~al.
\newblock {REPA-E}: Unlocking {VAE} for end-to-end tuning with latent diffusion
  transformers.
\newblock In \emph{ICCV}, pages 18262--18272, 2025.

\bibitem[Liu et~al.(2026)Liu, Ottesen, Nguyen, et~al.]{liu2026tracer}
Qinghui Liu, Jon~Andr{\'e} Ottesen, Thu Nguyen, et~al.
\newblock Forecasting brain tracer distribution from pre-contrast {MRI}: A
  comparison of direct regression and flow matching.
\newblock \emph{arXiv preprint arXiv:2609.22377}, 2026.

\bibitem[Loshchilov and Hutter(2019)]{loshchilov2019adamw}
Ilya Loshchilov and Frank Hutter.
\newblock Decoupled weight decay regularization.
\newblock In \emph{ICLR}, 2019.

\bibitem[Lotter et~al.(2017)Lotter, Kreiman, and Cox]{lotter2017prednet}
William Lotter, Gabriel Kreiman, and David Cox.
\newblock Deep predictive coding networks for video prediction and unsupervised
  learning.
\newblock In \emph{ICLR}, 2017.

\bibitem[Lotz et~al.(2023)Lotz, Weiss, van~der Laak,
  et~al.]{lotz2023comparison}
Johannes Lotz, Nick Weiss, Jeroen van~der Laak, et~al.
\newblock Comparison of consecutive and restained sections for image
  registration in histopathology.
\newblock \emph{Journal of Medical Imaging}, 10\penalty0 (6):\penalty0 067501,
  2023.

\bibitem[Lowe(2004)]{lowe2004sift}
David~G. Lowe.
\newblock Distinctive image features from scale-invariant keypoints.
\newblock \emph{International Journal of Computer Vision}, 60\penalty0
  (2):\penalty0 91--110, 2004.

\bibitem[Lu et~al.(2024)Lu, Chen, Williamson, et~al.]{lu2024conch}
Ming~Y. Lu, Bowen Chen, Drew F.~K. Williamson, et~al.
\newblock A visual-language foundation model for computational pathology.
\newblock \emph{Nature Medicine}, 30\penalty0 (3):\penalty0 863--874, 2024.

\bibitem[Luc et~al.(2017)Luc, Neverova, Couprie, et~al.]{luc2017predicting}
Pauline Luc, Natalia Neverova, Camille Couprie, et~al.
\newblock Predicting deeper into the future of semantic segmentation.
\newblock In \emph{ICCV}, 2017.

\bibitem[Mudaliar et~al.(2016)Mudaliar, Speiser, and
  Hutchens]{mudaliar2016changing}
Kumaran Mudaliar, Jodi Speiser, and Kelli~A. Hutchens.
\newblock Changing dermatopathology protocols for processing small skin
  biopsies.
\newblock \emph{The American Journal of Dermatopathology}, 38\penalty0
  (6):\penalty0 409--412, 2016.

\bibitem[Murphy(1988)]{murphy1988skill}
Allan~H. Murphy.
\newblock Skill scores based on the mean square error and their relationships
  to the correlation coefficient.
\newblock \emph{Monthly Weather Review}, 116\penalty0 (12):\penalty0
  2417--2424, 1988.

\bibitem[Oquab et~al.(2024)Oquab, Darcet, Moutakanni, et~al.]{oquab2024dinov2}
Maxime Oquab, Timoth{\'e}e Darcet, Th{\'e}o Moutakanni, et~al.
\newblock {DINOv2}: Learning robust visual features without supervision.
\newblock \emph{Transactions on Machine Learning Research}, 2024.

\bibitem[Otsu(1979)]{otsu1979threshold}
Nobuyuki Otsu.
\newblock A threshold selection method from gray-level histograms.
\newblock \emph{IEEE Transactions on Systems, Man, and Cybernetics}, 9\penalty0
  (1):\penalty0 62--66, 1979.

\bibitem[Ozyoruk et~al.(2022)Ozyoruk, Can, Darbaz, et~al.]{ozyoruk2022frozen}
Kutsev~Bengisu Ozyoruk, Sermet Can, Berkan Darbaz, et~al.
\newblock A deep-learning model for transforming the style of tissue images
  from cryosectioned to formalin-fixed and paraffin-embedded.
\newblock \emph{Nature Biomedical Engineering}, 6\penalty0 (12):\penalty0
  1407--1419, 2022.

\bibitem[Podell et~al.(2024)Podell, English, Lacey, et~al.]{podell2024sdxl}
Dustin Podell, Zion English, Kyle Lacey, et~al.
\newblock {SDXL}: Improving latent diffusion models for high-resolution image
  synthesis.
\newblock In \emph{ICLR}, 2024.

\bibitem[{Radboud University Medical Center}(2023)]{cobradata}
{Radboud University Medical Center}.
\newblock {COBRA}: Classification of basal cell carcinoma, risky skin tumors
  and abnormalities.
\newblock Registry of Open Data on AWS,
  \url{https://registry.opendata.aws/cobra}, 2023.
\newblock Accessed 2026-09-29.

\bibitem[Radford et~al.(2021)Radford, Kim, Hallacy, et~al.]{radford2021clip}
Alec Radford, Jong~Wook Kim, Chris Hallacy, et~al.
\newblock Learning transferable visual models from natural language
  supervision.
\newblock In \emph{ICML}, pages 8748--8763, 2021.

\bibitem[Rasp et~al.(2020)Rasp, Dueben, Scher, et~al.]{rasp2020weatherbench}
Stephan Rasp, Peter~D. Dueben, Sebastian Scher, et~al.
\newblock {WeatherBench}: A benchmark data set for data-driven weather
  forecasting.
\newblock \emph{Journal of Advances in Modeling Earth Systems}, 12\penalty0
  (11), 2020.

\bibitem[Roberts et~al.(2012)Roberts, Magee, Song,
  et~al.]{roberts2012registration}
Nicholas Roberts, Derek Magee, Yi Song, et~al.
\newblock Toward routine use of {3D} histopathology as a research tool.
\newblock \emph{The American Journal of Pathology}, 180\penalty0 (5):\penalty0
  1835--1842, 2012.

\bibitem[Rombach et~al.(2022)Rombach, Blattmann, Lorenz,
  et~al.]{rombach2022ldm}
Robin Rombach, Andreas Blattmann, Dominik Lorenz, et~al.
\newblock High-resolution image synthesis with latent diffusion models.
\newblock In \emph{CVPR}, pages 10684--10695, 2022.

\bibitem[Rueckert et~al.(1999)Rueckert, Sonoda, Hayes, et~al.]{rueckert1999ffd}
D. Rueckert, L.~I. Sonoda, C. Hayes, et~al.
\newblock Nonrigid registration using free-form deformations: Application to
  breast {MR} images.
\newblock \emph{IEEE Transactions on Medical Imaging}, 18\penalty0
  (8):\penalty0 712--721, 1999.

\bibitem[Scalbert et~al.(2026)Scalbert, Saillard, Peeters,
  et~al.]{scalbert2026hoptimus1}
Marin Scalbert, Charlie Saillard, Thomas Peeters, et~al.
\newblock {H-optimus-1}: A foundation model for computational histopathology.
\newblock \emph{Cancer Research}, 86\penalty0 (8\_Supplement):\penalty0 LB174,
  2026.

\bibitem[Song et~al.(2024)Song, Williams, Williamson, et~al.]{song2024tripath}
Andrew~H. Song, Mane Williams, Drew F.~K. Williamson, et~al.
\newblock Analysis of {3D} pathology samples using weakly supervised {AI}.
\newblock \emph{Cell}, 187\penalty0 (10):\penalty0 2502--2520.e17, 2024.

\bibitem[Song et~al.(2021)Song, Meng, and Ermon]{song2021ddim}
Jiaming Song, Chenlin Meng, and Stefano Ermon.
\newblock Denoising diffusion implicit models.
\newblock In \emph{ICLR}, 2021.

\bibitem[{Stability AI}(2022)]{stability2022ftmse}
{Stability AI}.
\newblock sd-vae-ft-mse.
\newblock \url{https://huggingface.co/stabilityai/sd-vae-ft-mse}, 2022.

\bibitem[Tian and Song(2026)]{tian2026sliceworld}
Yuanhe Tian and Yan Song.
\newblock {SliceWorld}: A predictive and controllable world-state model for
  {CT} report generation.
\newblock In \emph{NeurIPS}, 2026.

\bibitem[van Delft et~al.(2020)van Delft, Nelemans, Abdul~Hamid,
  et~al.]{vandelft2020bcc}
Lieke C.~J. van Delft, Patty~J. Nelemans, Myrurgia Abdul~Hamid, et~al.
\newblock Single versus multiple level sectioning for the subtyping of
  basal-cell carcinoma: A retrospective study.
\newblock \emph{Dermatology}, 236\penalty0 (3):\penalty0 237--240, 2020.

\bibitem[Vaswani et~al.(2017)Vaswani, Shazeer, Parmar,
  et~al.]{vaswani2017attention}
Ashish Vaswani, Noam Shazeer, Niki Parmar, et~al.
\newblock Attention is all you need.
\newblock In \emph{NeurIPS}, 2017.

\bibitem[Wang et~al.(2026{\natexlab{a}})Wang, Zheng, Bao,
  et~al.]{wang2026brainwm}
Chenhui Wang, Boyun Zheng, Liuxin Bao, et~al.
\newblock {Brain-WM}: Brain glioblastoma world model.
\newblock \emph{arXiv preprint arXiv:2603.07562}, 2026{\natexlab{a}}.

\bibitem[Wang et~al.(2026{\natexlab{b}})Wang, Byeon, Kim, Kwak, and
  Go]{wang2026pathos2vd}
Jiamu Wang, Keunho Byeon, Ji-Uk Kim, Jin~Tae Kwak, and Heounjeong Go.
\newblock {PathoS2VD}: From {2D} histopathology to pseudo {Z}-stack
  representations.
\newblock In \emph{ACCV}, 2026{\natexlab{b}}.
\newblock arXiv:2611.05974.

\bibitem[Wu et~al.(2025)Wu, Li, Zhou, et~al.]{wu2025qwenimage}
Chenfei Wu, Jiahao Li, Jingren Zhou, et~al.
\newblock {Qwen-Image} technical report.
\newblock \emph{arXiv preprint arXiv:2508.02324}, 2025.

\bibitem[Xiang et~al.(2026)Xiang, Li, Hou, et~al.]{xiang2026mupad}
Jinxi Xiang, Mingjie Li, Siyu Hou, et~al.
\newblock A generative foundation model for multimodal histopathology.
\newblock \emph{arXiv preprint arXiv:2604.03635}, 2026.

\bibitem[Xie et~al.(2022)Xie, Reder, Koyuncu, et~al.]{xie2022otls}
Weisi Xie, Nicholas~P. Reder, Can Koyuncu, et~al.
\newblock Prostate cancer risk stratification via nondestructive {3D} pathology
  with deep learning--assisted gland analysis.
\newblock \emph{Cancer Research}, 82\penalty0 (2):\penalty0 334--345, 2022.

\bibitem[Xie et~al.(2023)Xie, Reder, Koyuncu, et~al.]{xie2023pcadata}
Weisi Xie, Nicholas~P. Reder, Can~Fahrettin Koyuncu, et~al.
\newblock {3D} pathology of prostate biopsies with biochemical recurrence
  outcomes: Raw {H\&E}-analog datasets and image translation-assisted
  segmentation in {3D} ({ITAS3D}) datasets ({PCa\_Bx\_3Dpathology}).
\newblock The Cancer Imaging Archive, Version 1,
  \url{https://doi.org/10.7937/44MA-GX21}, 2023.

\bibitem[Xu et~al.(2026)Xu, Zhuang, Zhu, et~al.]{xu2026spaceland}
Fangfang Xu, Zhenfeng Zhuang, Yun Zhu, et~al.
\newblock Spaceland: Histology-guided reconstruction of high-resolution
  whole-organ {3D} molecular atlases from sparse spatial transcriptomics.
\newblock \emph{bioRxiv preprint doi:10.64898/2026.07.23.739686}, 2026.

\bibitem[Yang et~al.(2025)Yang, Wang, Liu, et~al.]{yang2025mewm}
Yijun Yang, Zhao-Yang Wang, Qiuping Liu, et~al.
\newblock Medical world model.
\newblock In \emph{ICCV}, pages 8319--8329, 2025.

\bibitem[Yaniv et~al.(2018)Yaniv, Lowekamp, Johnson,
  et~al.]{yaniv2018simpleitk}
Ziv Yaniv, Bradley~C. Lowekamp, Hans~J. Johnson, et~al.
\newblock {SimpleITK} image-analysis notebooks: a collaborative environment for
  education and reproducible research.
\newblock \emph{Journal of Digital Imaging}, 31\penalty0 (3):\penalty0
  290--303, 2018.

\bibitem[Zhang et~al.(2023)Zhang, Rao, and Agrawala]{zhang2023controlnet}
Lvmin Zhang, Anyi Rao, and Maneesh Agrawala.
\newblock Adding conditional control to text-to-image diffusion models.
\newblock In \emph{ICCV}, pages 3836--3847, 2023.

\bibitem[Zhang et~al.(2018)Zhang, Isola, Efros, et~al.]{zhang2018lpips}
Richard Zhang, Phillip Isola, Alexei~A. Efros, et~al.
\newblock The unreasonable effectiveness of deep features as a perceptual
  metric.
\newblock In \emph{CVPR}, pages 586--595, 2018.

\bibitem[Zhou et~al.(2025)Zhou, Pan, LeCun, et~al.]{zhou2025dinowm}
Gaoyue Zhou, Hengkai Pan, Yann LeCun, et~al.
\newblock {DINO-WM}: World models on pre-trained visual features enable
  zero-shot planning.
\newblock In \emph{ICML}, pages 79115--79135, 2025.

\end{thebibliography}
